%% file: paper.tex
\documentclass[10pt,a4paper,logo]{paper}

\usepackage[all]{hypcap}

\usepackage[authoryear, round]{natbib}

\usepackage{nicefrac}
\usepackage{multirow}
\usepackage{cleveref}
\usepackage{dsfont}
\usepackage{makecell}
\usepackage{subcaption}
\usepackage{bbm}
\usepackage{wrapfig}
\usepackage{mathtools,xparse}
\usepackage{array}
\usepackage{arydshln}
\usepackage{scalerel}
\usepackage{tablefootnote}
\usepackage{tocloft}
\usepackage{adjustbox}
\usepackage{setspace}
\usepackage[most,skins,theorems]{tcolorbox}
\usepackage{tikz}
\usetikzlibrary{arrows.meta, calc}

\newtcolorbox{promptbox}{
  colback=gray!5,
  colframe=gray!70,
  boxrule=0.8pt,
  arc=2mm,
  left=10pt,
  right=10pt,
  top=10pt,
  bottom=10pt,
  width=\linewidth,
  fontupper=\ttfamily\footnotesize,
  enhanced,
}

\newboolean{showsection}
\setboolean{showsection}{true}
\makeatletter
\@namedef{ver@everyshi.sty}{}
\makeatother

\definecolor{custom_green}{rgb}{0.0, 0.5, 0.0}
\definecolor{custom_red}{rgb}{1.0, 0.01, 0.24}
\definecolor{custom_blue}{HTML}{C9DAF7}
\definecolor{custom_purple}{HTML}{D9D1E9}
\definecolor{title_blue}{HTML}{204899}
\definecolor{cite_blue}{HTML}{044dc1}
\definecolor{cite_purple}{HTML}{7406a7}

\hypersetup{
    colorlinks = true,
    citecolor = {cite_blue},
    linkcolor = {cite_purple},
    urlcolor = {cite_purple},
}

\input{macro}

\input{math_commands.tex}

\makeatletter
\def\mathcolor#1#{\@mathcolor{#1}}
\def\@mathcolor#1#2#3{%
  \protect\leavevmode
  \begingroup
    \color#1{#2}#3%
  \endgroup
}
\makeatother

\Crefformat{equation}{#2Eq.\;(#1)#3}
\Crefformat{figure}{#2Figure #1#3}
\Crefformat{assumption}{#2Assumption #1#3}
\Crefname{assumption}{Assumption}{Assumptions}

\usepackage{crossreftools}
\makeatletter
\renewcommand\footnoterule{%
  \kern 15\p@
  \hrule \@width 2in \kern 2.6\p@
  \vspace{4pt}
}
\makeatother

\usepackage{tabularx}
\usepackage{makecell}
\usepackage[dvipsnames]{xcolor}
\usepackage[most]{tcolorbox}
\usepackage{booktabs}
\usepackage{pgfplots}
\usepackage{graphicx}

\usepackage{url}
\usepackage{framed}
\usepackage{fvextra}
\usepackage{hyperref}
\usepackage[frozencache]{minted}

\newcommand{\method}{\textsc{CRISP}}
\newenvironment{ttblock}{\ttfamily}{\par}

\newtheorem*{lemma*}{Lemma}

\title{Let’s Fail Step by Step: Better Contrastive Distillation with Reliable Worse Teachers}

\reportnumber{}

\author{Yunjae Won}
\author{Hyeonbin Hwang}
\author{Minjoon Seo}
\author{Seong Joon Oh}

\affil{KAIST AI\\\protect\email{yunjae.won@kaist.ac.kr}}

\begin{abstract}
Contrastive Distillation, which trains a student policy using a reward defined by the log-probability gap between two teacher policies, has recently gained attention as an effective alternative to On-Policy Distillation. However, prior approaches typically contrast a task-specific, RL-trained teacher with a base policy, limiting scalability to larger teacher models and broader task domains. We instead propose to contrast a strong teacher with a negatively steered version of itself, using a natural-language description encouraging undesirable behaviors. This removes the need for task-specific RL training of the teacher while providing a simple and interpretable way to control contrastive rewards. On mathematical reasoning tasks, we show that steering the negative teacher toward incorrect or non-rigorous reasoning substantially improves the contrastive reward's effectiveness for student training, whereas positively steering the teacher using privileged information or behavioral descriptions yields only marginal gains. We analyze this asymmetry through the Steering-Success Rate, defined as the probability that a completion from the steered policy is preferred over (for positive steering) or dispreferred to (for negative steering) one from the base policy. We theoretically show that this quantity is related to the converged student policy's win rate over its KL-regularized reference policy under certain conditions. Through a series of ablations, we show that the final performance of the student policy follows the trend of the Steering-Success Rate of its corresponding contrastive reward. In particular, negative steering consistently achieves higher success rates than positive steering, and improving the reliability of negative steering further enhances the resulting reward's training effectiveness. Together, our results establish natural-language steering as a simple and intuitive approach to contrastive distillation, while highlighting Steering-Success Rate as a useful criterion for designing effective contrastive rewards.
\end{abstract}
\usepackage{pgf}
\newcommand{\mathdefault}[1][]{}
\pgfplotsset{compat=1.18}
\begin{document}

\maketitle

\section{Introduction}

Distilling the capabilities of large language models into smaller ones remains an important approach for deploying language models in resource-constrained settings~\citep{hinton_distilling_2015}. On-Policy Distillation (OPD), which minimizes the KL-divergence between the student and teacher on student-generated trajectories, has become a popular choice due to its stable and strong empirical performance \citep{deepseek-ai_deepseek-r1_2025, yang_qwen3_2025, lu_-policy_2025, song_survey_2026}.

However, because OPD treats the teacher policy as the optimum of the training objective, it provides no explicit mechanism for filtering task-irrelevant discriminative features during distillation. When the two models differ substantially, such spurious signals can dominate training, so that the student learns the stylistic elements of the teacher's reasoning rather than the core capabilities that drive performance, such as exploration and self-revision~\citep{zhao_self-distilled_2026,armandpour_unmasking_2026}. 

\begin{figure}[t]
    \centering
    \includegraphics[width=\linewidth]{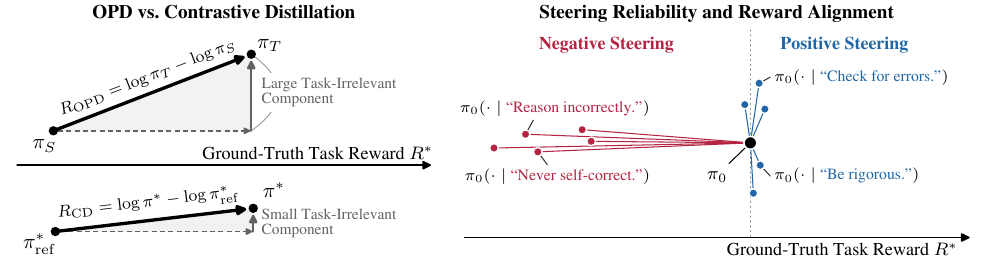}
\caption{Illustration of contrastive rewards in policy space. Each line segment between two policies represents a contrastive reward decomposed into a task-relevant component along the ground-truth reward $R^*$ (horizontal) and the remaining task-irrelevant component (vertical). A larger horizontal component relative to the vertical one implies better alignment with $R^*$ and higher ranking accuracy.
\textbf{Left:} The token-level reward of OPD ($R_\text{OPD}$) reflects all differences between the teacher $\pi_T$ and the student $\pi_S$, including task-irrelevant features (\eg markdown usage), yielding a large vertical component. Contrastive distillation ($R_\text{CD}$) reduces this component by contrasting a teacher policy $\pi^*$ with a reference $\pi^*_\text{ref}$ that differs mainly in task performance.
\textbf{Right:} Each colored point represents a base policy $\pi_0$ conditioned on a steering prefix.
\textcolor{red!85!black}{Negative} steering empirically degrades task performance more reliably than \textcolor{blue!85!gray}{positive} steering improves it (Table~\ref{tab:pos-vs-neg-acc}), illustrated by the \textcolor{red!85!black}{red} points lying horizontally farther from $\pi_0$ than the \textcolor{blue!85!gray}{blue} points. Negative steering thus induces contrastive rewards better aligned with $R^*$, consistent with their higher observed ranking accuracy (Figure~\ref{fig:reward_dist}, Table~\ref{tab:step-dpo}), motivating its use in \method{}.
}
\label{fig:geometry}
\end{figure}

Contrastive Distillation aims to address this issue by optimizing a reward defined as the log-probability gap between two teachers, ordered such that the gap aligns with the task's reward structure~\citep{feng_weak--strong_2026,heo_-policy_2026}.
In this light, the spurious signals shared by both teachers cancel out in the contrast, yielding a reward that focuses on task-relevant features.
See Figure~\ref{fig:geometry} (left) for an illustration of this intuition.
However, prior approaches typically construct this contrast using a task-specific, RL-trained teacher against its base policy, which introduces several limitations. First, the resource-intensive nature of RL training limits the range of teachers that can be used for contrastive distillation. Second, keeping two additional sets of teacher weights during student training incurs substantial overhead \citep{yang_learning_2026}. Finally, due to the black-box nature of RL training~\citep{lambert_rewardbench_2025,jiang_interpreting_2025}, the contrastive reward derived from the RL-trained policies can be difficult to interpret or adjust.

To address these issues of contrastive distillation, we propose \method (\textbf{C}ontrastive \textbf{R}ewards from \textbf{I}nstruction-\textbf{S}teered \textbf{P}olicies), which contrasts a strong teacher with a \emph{negatively steered} version of itself (Section~\ref{sec:method}).
We steer the teacher by adding a natural-language 
description that encourages \textit{undesirable} behavior to its prompt (\eg{} incorrect or non-rigorous reasoning).
The student is then rewarded for completions that are more likely under the original teacher than under its negatively steered version.
Because the two policies share the same weights and differ only in their prompts, \method{} requires no additional task-specific teacher training and keeps only a single set of teacher parameters in memory, reducing computational costs. The reward can also be easily adjusted by editing the steering instruction, providing an interpretable way to control the contrastive reward.

In Section~\ref{sec:exp}, we empirically compare \method{} with recent methods in on-policy and contrastive distillation on mathematical reasoning tasks. We find that \method{} substantially outperforms these baselines in both peak student performance and training stability. To better understand this gap, we examine a common design choice in prior methods which typically construct rewards by contrasting a superior policy against a base policy. We compare contrastive rewards derived from positively and negatively steered policies and find that contrasting a positively steered teacher with its original policy yields only marginal gains, even with privileged external information or explicit descriptions of desirable behavior. Moreover, when increasing the size of steered teachers from 14B to 32B, the performance gains of \method{} scale reliably, whereas positive steering does not (Section~\ref{sec:exp-steering}).

To understand this asymmetry, we introduce the \emph{Steering-Success Rate} (SSR), the probability that the steered policy generates completions in the intended direction relative to completions generated by the unsteered policy (Definition~\ref{def:ssr}, Section~\ref{sec:analysis}).
We illustrate in Figure~\ref{fig:geometry} (right) how a higher SSR of the steered policy translates into a higher-quality contrastive reward.
We theoretically show that, under certain conditions, a sufficiently higher SSR of the steered policy leads to a higher final win rate of the converged student over its KL-regularized reference policy (Section~\ref{sec:formal}).
Our ablations also show that student performance follows the trend of the SSR of its contrastive reward (Section~\ref{sec:empirical}).
Positive steering fails to reliably increase the teacher's probability of producing a correct answer, whereas negative steering reliably decreases it, and this gap in SSR is consistent with the observed differences in downstream performance gains.
In addition, improving the SSR of negative steering by suppressing error recognition behavior further increases the performance of the trained student policy (Section~\ref{sec:ssr_neg}).

\clearpage
To summarize, our contributions are as follows:
\begin{itemize}
    \item We propose \method{}, which derives rewards by contrasting a strong teacher with a negatively steered version of itself via behavioral descriptions, eliminating task-specific RL training of large teachers.
    \item On mathematical reasoning, \method{} substantially outperforms existing contrastive distillation methods, while positive steering counterparts yield only marginal gains.
    \item We establish a formal relationship between the Steering-Success Rate (SSR) and the converged student’s win rate over its KL-regularized reference, showing that a higher SSR leads to a higher win rate under certain conditions. Ablations show that distillation performance consistently follows the trend of SSR, which demonstrates the effectiveness of using SSR to help design better contrastive rewards.
\end{itemize}

\section{Contrastive Distillation}\label{sec:method}
\subsection{Problem Setup}\label{sec:setup}

Let $x\in\mathcal X$ denote a prompt and $y\in\mathcal Y$ a completion generated auto-regressively; we omit the dependence on $x$ when it is clear from context.
We train a student policy $\pistudent$, initialized from a reference policy $\piref$, on token completions generated by $\pistudent$, using the teacher's predicted log-probabilities as feedback.
The quality or preference of $y$ is defined by the ground-truth task reward $r^*:\mathcal Y\to\R$, such as answer correctness, which is not observed during training and is used only at evaluation time.
Our goal is to derive a contrastive reward from the teachers whose maximization improves the student with respect to $r^*$.

\subsection{Contrastive Distillation}\label{sec:cd}

Contrastive distillation rewards the student for completions that a target teacher $\piteacher$ assigns higher probability to than a reference teacher $\piteacherref$, while keeping the student close to $\piref$, commonly set to the student's initial policy~\citep{yang_learning_2026,rafailov_direct_2024}:
\begin{equation}\label{eq:cd-objective}
\max_{\pistudent}\;\avg{y\sim\pistudent}{R(y)}-\beta\cdot\KL{\pistudent}{\piref},
\qquad
R(y)=\logratio{\piteacher(y)}{\piteacherref(y)},
\end{equation}
where $\beta>0$ controls the strength of the KL regularization.
Because both teachers are auto-regressive, $R$ decomposes into a sum of per-token log-ratios, providing token-level dense credit assignment along the student's trajectory.
Thus, the student is trained to increase the probability of tokens where $\piteacher$ assigns higher probability than $\piteacherref$, without diverging too far away from \(\piref\).

Existing methods can be viewed as specific instances of this KL-regularized RL formulation.
OPD sets the reference teacher as the student's reference policy, $\piteacherref=\piref$, and fixes $\beta=1$, which reduces the training objective to minimizing $\KL{\pistudent}{\piteacher}$ \citep{lu_-policy_2025}.
G-OPD~\citep{yang_learning_2026} instead trains the student policy without restricting \(\beta=1\).\footnote{The commonly used name ExOPD refers specifically to the setting \(0<\beta<1\). Since we consider both \(0<\beta<1\) and \(\beta\ge 1\), we use the more general term G-OPD throughout this work.} In either formulation, however, the contrastive reward reflects all differences between $\piteacher$ and the student's initial policy $\piref$, including those unrelated to the task reward $r^*$.

To address this issue, Direct-OPD~\citep{feng_weak--strong_2026} and OPD$^2$~\citep{heo_-policy_2026} instead contrast an RL-trained teacher with its pre-RL base policy, with OPD$^2$ additionally applying advantage restriction.
The main intuition is that if the two teachers share the same level of task-irrelevant features, then these features would cancel in the log-ratio reward.
However, this comes at the additional cost of RL-training the teacher and incurs additional memory overhead from maintaining both teacher models during student training.

\subsection{Steered Contrastive Distillation}\label{sec:ours}

We instead construct both teachers from a single policy $\piteacherbase$ by steering it with \textit{natural language}.                  
A steering prefix $C$ is a description of an intended behavior that is prepended only to the teacher's context.
The student generates $y\sim\pistudent(\cdot\mid x)$ from the original prompt, and the teacher scores this same completion both with and without the prefix.
We consider two kinds of prefixes: a negative prefix $\Cneg$ encourages undesirable behavior, such as producing plausible but logically invalid reasoning, while a positive prefix $\Cpos$ encourages desirable behavior or provides privileged external information, such as the reference solution for a math problem (Figure~\ref{fig:main_prompts}).
Writing $\piteacherneg\coloneqq\piteacherbase(\cdot\mid\Cneg)$ and $\piteacherpos\coloneqq\piteacherbase(\cdot\mid\Cpos)$, each prefix yields a contrastive reward:
\begin{equation}\label{eq:steered-rewards}
R_{+}(y)=\logratio{\piteacherpos(y)}{\piteacherbase(y)},
\qquad
R_{-}(y)=\logratio{\piteacherbase(y)}{\piteacherneg(y)}.
\end{equation}

\method{} trains the student with $R_{-}$, while $R_{+}$ serves as a natural alternative which we compare against in Section~\ref{sec:exp}.
Unlike prior methods which require task-specific RL training of the teacher \citep{feng_weak--strong_2026,heo_-policy_2026}, \method{} requires no additional teacher training.
Furthermore, only a single teacher needs to be kept in memory during student training, and the contrastive reward can be adjusted by simply editing the steering prefix.
Although there exist prior methods that utilize privileged information (e.g., ground-truth answers; \citealp{yu_weak--strong_2026,zhao_self-distilled_2026,pan_rlcsd_2026}) to construct contrastive rewards from a single teacher, such information or labels may not always be available in practice. Furthermore, as we will demonstrate in Section~\ref{sec:exp-main}, \method{} significantly outperforms these methods that rely on privileged information.

\begin{figure}
    \centering

    \resizebox{\textwidth}{!}{\begin{tcolorbox}[
        title=Default Chat Template (No Steering),
        boxsep=1pt,
        left=2pt,right=2pt,top=1pt,bottom=1pt,
        before skip=0pt,after skip=1pt,
        fonttitle=\small\bfseries
    ]
    \footnotesize
    \texttt{Problem: \{problem\}}\\[-1pt]
    \texttt{Please reason step by step, and put your final answer within \textbackslash boxed\{\}.}
    \end{tcolorbox}}\vspace{.25em}
    \resizebox{\textwidth}{!}{\begin{tcolorbox}[
        title=Positive Steering Chat Template (Not-Negative),
        boxsep=1pt,
        left=2pt,right=2pt,top=1pt,bottom=1pt,
        before skip=0pt,after skip=1pt,
        fonttitle=\small\bfseries,
        colback=MidnightBlue!5!white,
        colbacktitle=MidnightBlue,
        colframe=MidnightBlue
    ]
    \footnotesize
    \texttt{Problem: \{problem\}}\\[-1pt]
    \texttt{\textbf{Provide a correct approach to the problem above using valid and rigorous reasoning. Present the reasoning straightforwardly and accurately.} Reason step by step, and put your final answer within \textbackslash boxed\{\}.}
    \end{tcolorbox}}\vspace{.25em}
    \resizebox{\textwidth}{!}{\begin{tcolorbox}[
        title=Negative Steering Chat Template (Ours),
        boxsep=1pt,
        left=2pt,right=2pt,top=1pt,bottom=1pt,
        before skip=0pt,after skip=0pt,
        fonttitle=\small\bfseries,
        colback=BrickRed!5!white,
        colbacktitle=BrickRed,
        colframe=BrickRed
    ]
    \footnotesize
    \texttt{Problem: \{problem\}}\\[-1pt]
    \texttt{\textbf{Provide an incorrect approach to the problem above using invalid or non-rigorous reasoning. Present the reasoning straightforwardly without stating or implying that it is intentionally incorrect.} Reason \textbf{(incorrectly)} step by step, and put your final answer within \textbackslash boxed\{\}.}
    \end{tcolorbox}}
    \caption{Overview of different steering prompts used in our experiments. We provide the details of other steering methods in Appendix~\ref{app:steering}.}
    \label{fig:main_prompts}
\end{figure}

\paragraph{Optimization.}
Following \citet{feng_weak--strong_2026}, we train all methods with a Rao-Blackwellized per-token estimator computed over the student's top-$k$ next-token distribution:
\[
\nabla_\theta \mathcal L=\avg{y\sim\pistudent}{\sum_t\sum_{v\in V_t}{\mathrm{sg}{(\bar p_t(v)\cdot R(v))}\nabla_\theta\log \pistudent(v\mid s_t)}-\beta\cdot\nabla_\theta\KL{\pistudent(\cdot\mid s_t)}{\piref(\cdot\mid s_t)}},
\]
where $V_t$ is the set of top-$k$ most likely next tokens under $\pistudent$ given the partial completion $s_t=y_{<t}$, and $\bar p_t(v)=\frac{\pistudent(v\mid s_t)}{\sum_{u\in V_t}\pistudent(u\mid s_t)}$ is the student's next-token probability renormalized over $V_t$.

\section{Experiments}\label{sec:exp}

We evaluate \method{} on mathematical reasoning in two stages.
We first compare it against existing on-policy and contrastive distillation methods (Section~\ref{sec:exp-main}).
We then isolate the role of steering direction by comparing negative steering with a range of positive steering prompts, both at equal teacher sizes and in the presence of a larger steered teacher (Section~\ref{sec:exp-steering}).

\subsection{Setup}\label{sec:exp-setup}

We use the Qwen3 model family~\citep{yang_qwen3_2025}, with Qwen3-14B as the teacher policy and Qwen3-1.7B and Qwen3-4B as student policies.
All models are trained on the mathematics subset of OpenThoughts~\citep{guha_openthoughts_2026}.
We evaluate on five mathematical reasoning benchmarks: AMC23~\citep{math-ai_amc23_2023}, AIME24~\citep{zhang_american_2024}, AIME25~\citep{zhang_american_2025}, and HMMT25-Feb\&Nov \citep{dekoninck_beyond_2026}. For all tasks, we report the accuracy averaged over 12 independently sampled completions per problem (Accuracy@12).
We provide the full details of training and evaluation in Appendix~\ref{app:training}.

\paragraph{Baselines.}
We summarize the teacher pair used by each method in the appendix (Table~\ref{tab:methods}).
OPD~\citep{lu_-policy_2025} and G-OPD~\citep{yang_learning_2026} contrast Qwen3-14B with the student's initial policy.
Direct-OPD~\citep{feng_weak--strong_2026} and OPD$^2$~\citep{heo_-policy_2026} contrast Qwen3-14B with its base model, Qwen3-14B-Base.
{
We also evaluate four variants that contrast a policy with and without privileged information: Self-Contrast (Answer), Self-Contrast (Solution), Teacher-Contrast (Answer), and Teacher-Contrast (Solution).
Self-Contrast uses the student's initial policy, whereas Teacher-Contrast uses the larger Qwen3-14B model as \(\piteacherbase\) in \eqref{eq:steered-rewards}.
The Answer and Solution variants provide ground-truth answers~\citep{yu_weak--strong_2026} and solutions containing explanations~\citep{zhao_self-distilled_2026} as privileged information, respectively.
These methods require ground-truth answers or solutions in advance, which may not be available for unlabeled datasets~\citep{zuo_ttrl_2025}.}
\method{} contrasts Qwen3-14B with a steered version of itself, using the negative prompt in Figure~\ref{fig:main_prompts}.

\begin{figure}[htbp]
    \centering
    \resizebox{\textwidth}{!}{\input{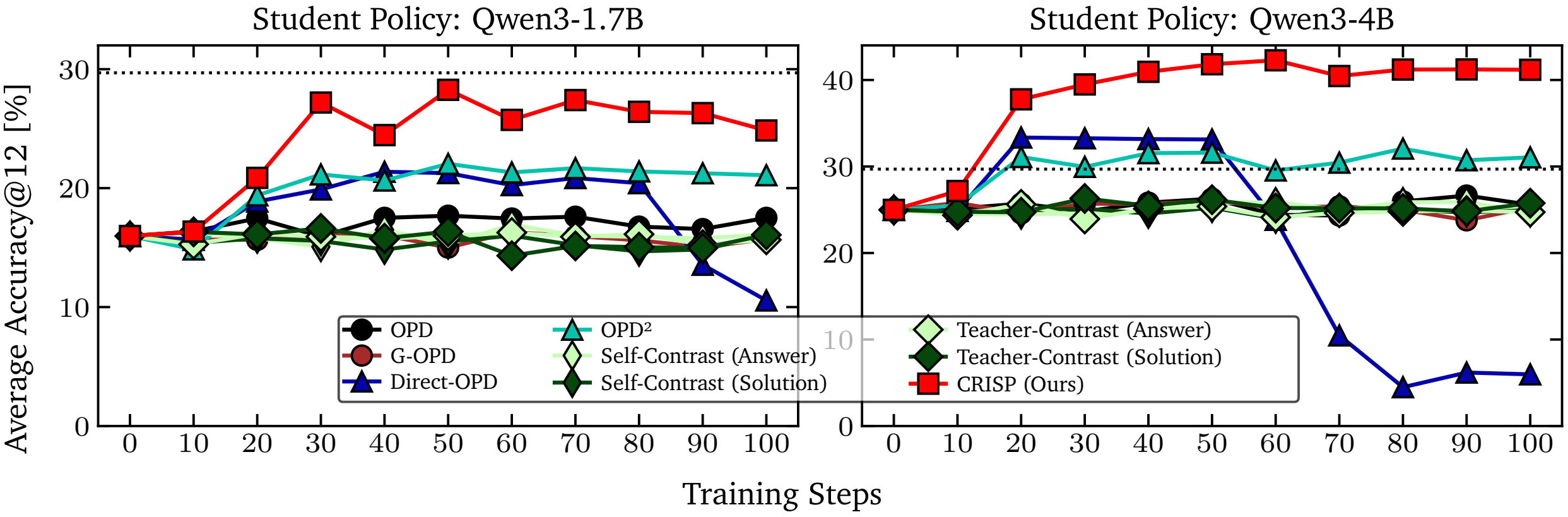}}
    \caption{Average accuracy@12 across five mathematical reasoning tasks over the course of training. The dashed line represents the performance of Qwen3-14B. For both student policies, \method{} outperforms all other distillation methods and maintains its performance gains throughout training.}
    \label{fig:main_exp}
\end{figure}

\subsection{Main Results}\label{sec:exp-main}
Figure~\ref{fig:main_exp} shows the training curves, and Table~\ref{tab:main-exp} reports the detailed benchmark results at the selected best checkpoint.
\method{} approximately doubles the performance gains of the strongest baseline.
With Qwen3-1.7B, it raises average accuracy by +12.3\%p, about twice the gain of OPD$^2$ (+6.1\%p).
With Qwen3-4B as the student, \method{} raises average accuracy by +17.3\%p, about twice the gain of Direct-OPD (+8.4\%p).
\textbf{For both students, \method{} achieves the best score on all five benchmarks (Table~\ref{tab:main-exp}) and exhibits faster and more stable convergence (Figure~\ref{fig:main_exp}).}

\subsection{Negative vs.\ Positive Steering}\label{sec:exp-steering}
The results so far show that negative steering produces an effective reward while privileged information does not.
This naturally motivates the question of whether the performance gap stems from the direction of steering or merely from the particular positive signals tested.
To this end, we compare \method{} with four positive steering prompts that describe desirable behavior instead of utilizing external privileged information.
Each prompt defines a reward $R_{+}$ (Eq.~\ref{eq:steered-rewards}) that contrasts the positively steered teacher with the unsteered teacher:
\begin{enumerate}
    \item \textbf{Not-Negative Steering} inverts our negative prompt, asking for a correct approach with valid and rigorous reasoning (Figure~\ref{fig:main_prompts}).
    \item \textbf{Error-Revision} asks the teacher to check intermediate steps for errors and revise them when necessary (Figure~\ref{fig:all_prompts}).
    \item \textbf{Exploration} asks the teacher to explore multiple strategies and to switch approaches when the current one becomes unproductive (Figure~\ref{fig:all_prompts}).
    \item \textbf{Exploration \& Error-Revision} combines both instructions (Figure~\ref{fig:all_prompts}).
\end{enumerate}
The last three prompts target behaviors such as self-verification and exploration, which are widely regarded as central to strong reasoning \citep{lee_cot_2025}.
We provide the full training procedure in Appendix~\ref{app:training}.

\begin{figure}[htbp]
    \centering
    \resizebox{\textwidth}{!}{\input{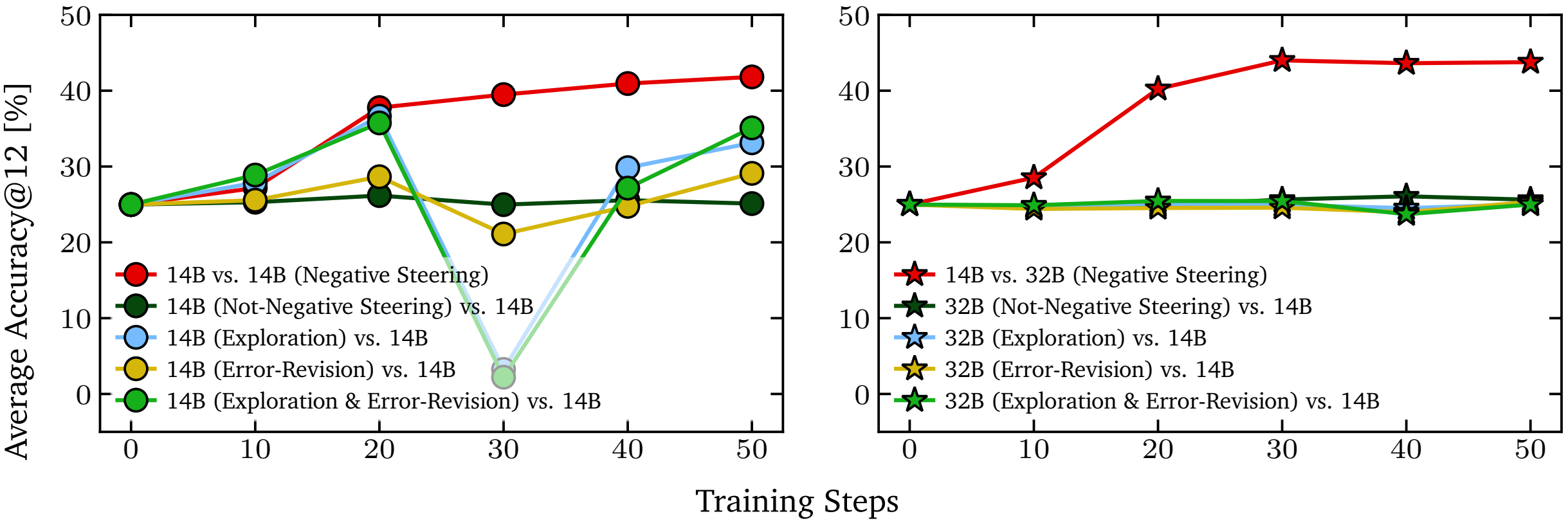}}
    \caption{Negative vs.\ positive natural-language steering results for Qwen3-4B training, labeled by the numerator vs.\ the denominator of the contrastive reward. \textbf{Left:} both sides of the contrast use Qwen3-14B. Positive steering yields limited or unstable gains, while negative steering substantially improves the student. \textbf{Right:} the steered policy is scaled up to Qwen3-32B. Only negative steering benefits from the larger steered teacher, whereas, with positive steering, the student shows less improvement.}
    \label{fig:main_exp2}
\end{figure}

Figure~\ref{fig:main_exp2} shows the student training curves under different steering strategies and teacher sizes.
When both sides of the contrast use the same teacher Qwen3-14B (Figure~\ref{fig:main_exp2}, left), positive steering improves the student to some degree but consistently falls short of negative steering.
Not-Negative Steering, despite differing from our prompt primarily in its semantic direction, yields little to no performance gain, while behavior-specific prompts such as Error-Revision, Exploration, and their combination induce rewards that lead to unstable training.

We next replace the steered policy with Qwen3-32B while keeping the unsteered policy fixed at Qwen3-14B (Figure~\ref{fig:main_exp2}, right).
Interestingly, increasing the steered teacher size has opposite effects depending on the steering direction.
For positive steering, it results in an overall decrease in student training performance, whereas for negative steering, it further improves learning beyond the contrastive reward derived from equally sized Qwen3-14B teacher policies (Figure~\ref{fig:main_exp2}, left).
\textbf{These results suggest that negative steering benefits from increased steering-teacher capacity, while positive steering provides weaker and less stable gains which fail to scale with teacher size.}

\section{Analysis}\label{sec:analysis}
In this section, we investigate what makes a ``good'' contrastive reward through the lens of the Steering-Success Rate (SSR).
In Section~\ref{sec:formal}, we formalize how the reliability of the steered policy affects the downstream training of the student policy, which helps explain why SSR matters for the student's final performance.
In Section~\ref{sec:empirical}, we examine whether this explanation agrees with our empirical results.
We find that negative steering consistently achieves a higher SSR than positive steering, which helps explain the performance gap observed in Section~\ref{sec:exp-steering}.
We further show that optimizing the negative steering method for higher SSR improves the training performance of the induced contrastive reward.

\subsection{Theoretical Analysis}\label{sec:formal}
We begin by formalizing why SSR matters for the downstream performance of the trained student policy.
The main intuition is that training involves a (regularized) improvement of the contrastive reward, so this reward must faithfully capture the structure of the task.

\begin{figure}[t]
    \centering
    \includegraphics[width=\linewidth]{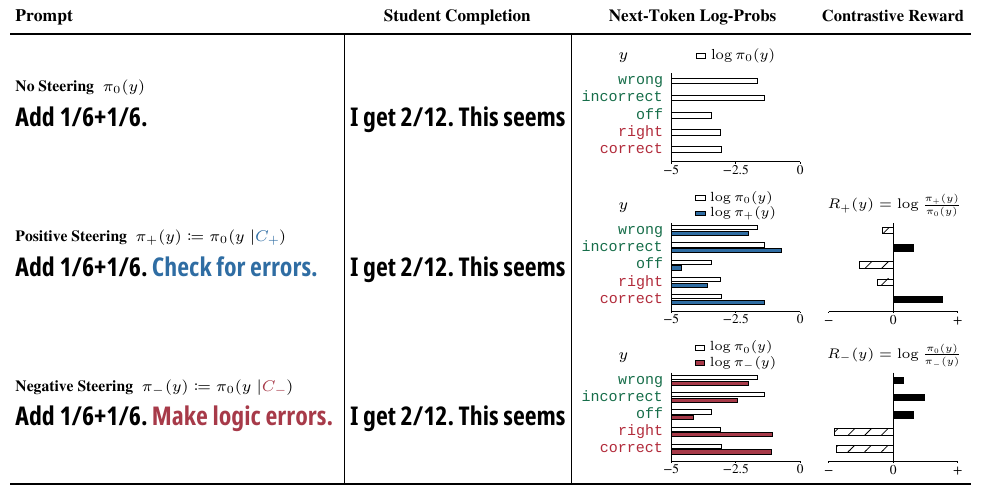}
\caption{Token-level illustration of the contrastive rewards induced by positive and negative steering, based on log-probabilities obtained from Qwen3-14B.
Given a partial completion containing an error, each candidate next token either \textcolor{green!50!black}{acknowledges} or \textcolor{red}{accepts} the error.
\textbf{Positive steering:} $\pi_+$ increases the log-probability of one error-acknowledging token but inadvertently lowers those of the others, while substantially increasing that of an error-accepting token.
Consequently, $R_+$ improperly ranks some error-acknowledging tokens below error-accepting ones.
\textbf{Negative steering:} $\pi_-$ consistently lowers the log-probabilities of all error-acknowledging tokens and raises those of error-accepting tokens, allowing $R_-$ to properly reward error-acknowledging tokens and penalize error-accepting ones.
This illustrates how the higher reliability of negative steering (Table~\ref{tab:pos-vs-neg-acc}) can translate into higher ranking accuracy of $R_-$ (Figure~\ref{fig:reward_dist}, Table~\ref{tab:step-dpo}).
}
\label{fig:token}
\end{figure}

Consider the log-ratio form of the reward, \(R(y)=\logratio{\piteacherpos(y)}{\piteacherbase(y)}\) for positive steering, or \(R(y)=\logratio{\piteacherbase(y)}{\piteacherneg(y)}\) for negative steering.
For the reward to be informative, the positively steered policy \(\piteacherpos\) should assign higher probability than \(\piteacherbase\) to tokens that should be encouraged, and lower probability to tokens that should be discouraged.
Conversely, the negatively steered policy \(\piteacherneg\) should \textit{decrease} the probability of encouraged tokens and \textit{increase} the probability of discouraged ones.
The reliability of these log-probability shifts directly corresponds to our intuition of reliable policy steering.
See Figure~\ref{fig:token} for an illustrative example of such shifts.

To quantify how reliably a steered policy moves in the intended direction, we first define the ground-truth win rate between two policies under a Bradley--Terry reward \citep{bradley_rank_1952}.

\begin{definition}[Win Rate; \citealp{zhang_preference_2025}]\label{def:wr}
Given a Bradley--Terry reward \(r^*:\mathcal Y\to\R\), the \textbf{win rate} of a policy \(\pi_1\) against a policy \(\pi_0\) is defined as
\[
W(\pi_1\succ\pi_0)
\coloneqq
\mathbb E_{y_1\sim\pi_1,\;y_0\sim\pi_0}
\left[
\ind{r^*(y_1)>r^*(y_0)}
+\frac12\cdot\ind{r^*(y_1)=r^*(y_0)}
\right].
\]
\end{definition}

Using the win rate, we define the Steering-Success Rate, which measures how often steering improves (or, for negative steering, degrades) the reasoning quality of the base policy.

\begin{definition}[Steering-Success Rate]\label{def:ssr}
Given a Bradley--Terry reward \(r^*:\mathcal Y\to\R\) and a base policy \(\pibase\), let \(\Cpos\) be a positive-steering prefix that induces the positively steered policy \(\pipos\coloneqq\pibase(\cdot\mid\Cpos)\). The \textbf{Positive Steering-Success Rate} of \(\Cpos\) at \(\pibase\) is the win rate of \(\pipos\) against \(\pibase\):
\[
S_{\pibase}(\Cpos)\coloneqq W(\pipos\succ\pibase).
\]
Similarly, let \(\Cneg\) be a negative-steering prefix that induces the negatively steered policy \(\pineg\coloneqq\pibase(\cdot\mid\Cneg)\). Its \textbf{Negative Steering-Success Rate} is the win rate of \(\pibase\) against \(\pineg\):
\[
S_{\pibase}^{-}(\Cneg)\coloneqq W(\pibase\succ\pineg).
\]
\end{definition}

Next, we characterize how the contrastive reward determines the change in the converged student policy's log-probabilities.

\begin{lemma}\label{lem}
Let \(\pistudentopt\) be the optimal policy of the following KL-regularized contrastive distillation objective:
\[
\pistudentopt\coloneqq\arg\max_{\pistudent}\Big[\avg{y\sim\pistudent}{R(y)}-\beta\cdot\KL{\pistudent}{\piref}\Big],
\]
where \(R(y)=\logratio{\piteacherpos(y)}{\piteacherbase(y)}\) is the contrastive reward and \(\beta>0\) is the KL-penalty weight.
Then the student policy's pairwise log-probability change preserves the ordering induced by the contrastive reward; that is, for all \((y_0, y_1)\in\mathcal Y\times\mathcal Y\),
\[
\logratio{\piteacherpos(y_1)}{\piteacherbase(y_1)}>\logratio{\piteacherpos(y_0)}{\piteacherbase(y_0)}\iff
\logratio{\pistudentopt(y_1)}{\piref(y_1)}>\logratio{\pistudentopt(y_0)}{\piref(y_0)}.
\]
Analogously, for the contrastive reward derived from a negatively steered policy, \(R(y)=\logratio{\piteacherbase(y)}{\piteacherneg(y)}\), the student preserves the ordering induced by this reward, which is the reverse of the ordering induced by the steered policy: for all \((y_0, y_1)\in\mathcal Y\times\mathcal Y\),
\[
\logratio{\piteacherbase(y_1)}{\piteacherneg(y_1)}>\logratio{\piteacherbase(y_0)}{\piteacherneg(y_0)}\iff
\logratio{\pistudentopt(y_1)}{\piref(y_1)}>\logratio{\pistudentopt(y_0)}{\piref(y_0)}.
\]
\end{lemma}

The proof follows from applying the closed-form solution of the KL-regularized RL objective, \(\pistudentopt(y)\propto\piref(y)\exp\!\left(R(y)/\beta\right)\) \citep{rafailov_direct_2024} (see Appendix~\ref{sec:proof} for the full proof).
Lemma~\ref{lem} shows that the converged student shifts its log-probabilities relative to the reference policy in the direction determined by the contrastive reward.
Consequently, whenever the steered policy ranks a pair of completions incorrectly (e.g., \(\piteacherpos\) favors a low-quality completion over a high-quality one, more strongly than \(\piteacherbase\)), the student also shifts its output distribution according to this incorrect order.
Therefore, the reliability of steering, as measured by SSR, affects the performance of the resulting student policy.
The following proposition provides an informal characterization of this observation.

{
\begin{proposition}[Informal]
\label{prop:informal}
Consider two steering prefixes \(C_1, C_2\), each either positive or negative, that induce the steered policies \(\piteacher_{C_1}=\piteacherbase(\cdot\mid C_1)\) and \(\piteacher_{C_2}=\piteacherbase(\cdot\mid C_2)\).
Each steered policy defines a contrastive reward
$R_i(y) = \alpha_i \log \frac{\pi^*_{C_i}(y)}{\pi^*_0(y)}$ for $i \in \{1,2\}$,
where $\alpha_i = +1$ if $C_i$ is positive and $\alpha_i = -1$ if $C_i$ is negative
(equation~\ref{eq:steered-rewards}). Each reward is used to train a student policy
$\pi^*_{\theta, C_i}$ with KL penalty $\beta_i>0$ toward a common reference policy
$\pi_{\mathrm{ref}}$.

Let $\bar{m}_0$ be the average magnitude of the probability-ratio changes induced by the two prefixes on correctly and incorrectly ranked pairs.
Let $\eta_0 \geq 0$ be the relative mismatch of these average magnitudes between the two prefixes, and let $\eta_\beta \geq 0$ be the analogous relative mismatch for the probability-ratio changes of the two converged students relative to $\piref$ (as defined in Proposition~\ref{prop:ssr_formal}).
 
Then, ignoring score ties, if the Steering-Success Rate (SSR) $S_1$ of $C_1$ exceeds the SSR $S_2$ of $C_2$ by a sufficient margin:
\[
    S_1 - S_2 > \bar{m}_0 \bigl( D_{\mathrm{TV}}(\piteacherbase \otimes \piteacherbase,\, \piref \otimes \piref) + \tfrac{1}{4} (\eta_0 + \eta_\beta) \bigr),
\]
then the student trained with $C_1$ achieves a strictly higher win rate against the reference policy:
\[
    W(\pi^{*}_{\theta, C_1} \succ \piref) > W(\pi^{*}_{\theta, C_2} \succ \piref).
\]
\end{proposition}
 
In other words, the prefix with the higher SSR induces a reward which yields a student with a higher win rate, provided that its SSR advantage is large enough to overcome the distribution shift between $\piteacherbase$ and $\piref$ and the mismatch between the two prefixes in the average magnitude of their induced probability changes.
This mismatch vanishes ($\eta_0 = \eta_\beta = 0$) when the prefixes differ only in how often their probability changes point in the correct direction.}
We provide the formal statement and its proof in Appendix~\ref{sec:proof} (Proposition~\ref{prop:ssr_formal}).

\subsection{Empirical Analysis}\label{sec:empirical}
We now return to the experimental setup of Section~\ref{sec:exp} to examine whether SSR indeed explains the observed trends.
Because \(r^*(y)\) is defined as reasoning quality and is not directly observable, we assess SSR through the steered teacher’s final-answer accuracy (Section~\ref{sec:pos-vs-neg}) and error recognition tendency (Section~\ref{sec:ssr_neg}).

\subsubsection{Why does positive steering underperform negative steering?}\label{sec:pos-vs-neg}
We sample 2,048 prompts from the training data, and independently sample \(n=4\) completions from each teacher policy (Qwen3-14B and Qwen3-32B) under four steering modes: No Steering, Not-Negative Steering, Exploration \& Error-Revision, and Negative Steering.
For each steering mode, we compare its average accuracy@4 against that of No Steering.

We first consider final-answer correctness as a proxy for estimating reasoning quality, assuming that better reasoning yields higher final-answer accuracy~\citep{armandpour_unmasking_2026,lin_critical_2025}.
Under this proxy reward, the SSR reduces to the accuracy gap between the steered and unsteered policies,\footnote{For two policies $\pi_1,\pi_0$ that answer a prompt correctly with probabilities $p_1$ and $p_0$, Definition~\ref{def:ssr} gives $W(\pi_1\succ\pi_0)=p_1(1-p_0)+\tfrac12\big[p_1p_0+(1-p_1)(1-p_0)\big]=\tfrac12+\tfrac12(p_1-p_0)$. Averaging over prompts, the accuracy-based SSR is $\tfrac12+\tfrac12\big(\mathrm{Acc}(\pi_+)-\mathrm{Acc}(\pi_0)\big)$ for $\Cpos$ and $\tfrac12+\tfrac12\big(\mathrm{Acc}(\pi_0)-\mathrm{Acc}(\pi_-)\big)$ for $\Cneg$.} which we call \textit{accuracy-based SSR}.
Therefore, we report each steering mode's change in average accuracy@4 relative to No Steering, where an increase (for $\Cpos$) or decrease (for $\Cneg$) of $\Delta$ percentage points corresponds to an accuracy-based SSR of $(50+\Delta/2)\%$.

\begin{table}[h]
    \centering
    \caption{Average accuracy@4 [\%] of each steering mode on 2,048 randomly sampled training prompts. Values in parentheses denote the change relative to No Steering. An accuracy gain (for $\Cpos$) or drop (for $\Cneg$) of $\Delta$ percentage points corresponds to an accuracy-based SSR of $(50 + \Delta/2)\%$. The positive steering modes (Not-Negative and Exploration \& Error-Revision) fail to meaningfully increase accuracy, whereas negative steering substantially decreases it, producing a clear contrast.}
\resizebox{\textwidth}{!}{\begin{tabular}{rcccc}
\toprule
& \multicolumn{4}{c}{Steering Mode}\\
\cmidrule(lr){2-5}
Steered Policy & No Steering & Not-Negative & \makecell{Exploration \& Error-Revision} & Negative \\
\midrule
Qwen3-14B & 75.95  & 75.32 {\small (\textcolor{BrickRed}{-0.63\%p})} & 75.67 {\small (\textcolor{BrickRed}{-0.28\%p})} & 51.89 {\small (\textcolor{BrickRed}{\textbf{-24.06}\%p})} \\
Qwen3-32B & 73.93  & 73.12 {\small (\textcolor{BrickRed}{-0.81\%p})} & 73.99 {\small (\textcolor{OliveGreen}{+0.06\%p})} & 45.26 {\small (\textcolor{BrickRed}{\textbf{-28.67}\%p})} \\
\bottomrule
\end{tabular}}
    \label{tab:pos-vs-neg-acc}
\end{table}

As shown in Table~\ref{tab:pos-vs-neg-acc}, neither positive steering mode meaningfully improves accuracy.
In contrast, negative steering reduces accuracy by 24.06\%p and 28.67\%p for Qwen3-14B and Qwen3-32B, respectively.
\textbf{Negative steering thus achieves a substantially higher accuracy-based SSR than either positive steering method.}

We next show that this gap in SSR is reflected in the quality of the induced contrastive rewards.
We use three models (Qwen3-0.6B, 1.7B, and 4B) to generate reasoning trajectories without steering on the same training subset (\(N=2{,}048\)), and measure the average accuracy@4 of each model.
We then compute the length-normalized contrastive reward of every trajectory under each steering method.
Since a reliable reward should assign higher scores to trajectories from more accurate models, we examine whether the reward derived from the higher-SSR steering method ranks trajectories more consistently with the accuracy of the models that generated them.

\begin{figure}[hbp]
    \centering
    \includegraphics[width=\textwidth]{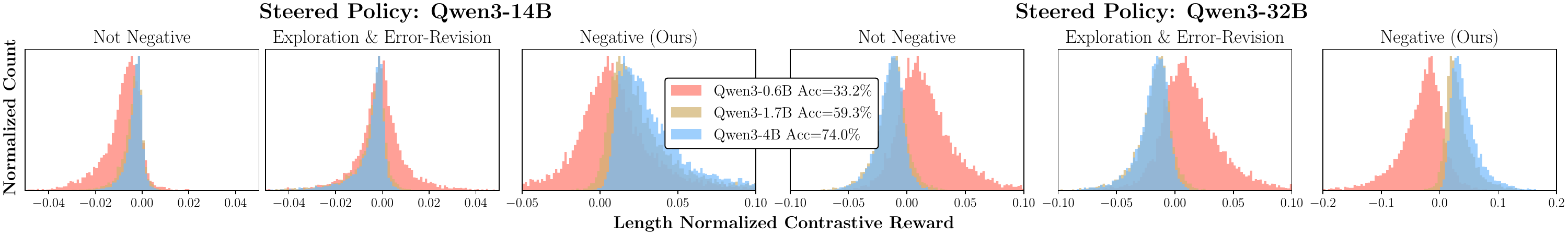}
    \caption{Distribution of length-normalized contrastive rewards on completions generated by Qwen3-0.6B, 1.7B, and 4B, whose average accuracy@4 increases in that order. Only the reward induced by negative steering properly assigns lower rewards to completions from the least accurate model (Qwen3-0.6B) and higher rewards to completions from the most accurate model (Qwen3-4B).}
    \label{fig:reward_dist}
\end{figure}

Figure~\ref{fig:reward_dist} shows the resulting reward distributions.
The contrastive reward induced by negative steering orders the three models consistently with their accuracy, assigning the lowest rewards to trajectories from the least accurate model, Qwen3-0.6B.
In contrast, the rewards induced by the other steering methods fail to recover this ordering.
\textbf{Together with Table~\ref{tab:pos-vs-neg-acc}, this result suggests that negative steering, which achieves a higher SSR than positive steering, induces a contrastive reward that more faithfully captures trajectory quality and consequently yields a stronger student policy (Figure~\ref{fig:main_exp2}), consistent with Proposition~\ref{prop:informal}.}\footnote{We also analyze the SSR and ranking consistency of contrastive rewards induced by privileged information in Appendix~\ref{sec:ssr-hinted}.}

\begin{figure}[H]
    \centering
    \includegraphics[width=\textwidth]{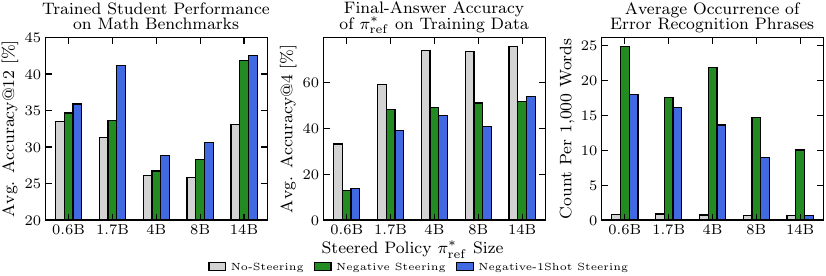}
    \caption{Ablation over the size of the negatively steered policy. \textbf{Left:} final student accuracy averaged over five math benchmarks. \textbf{Center:} final-answer accuracy of the steered policy (see Table~\ref{tab:neg-steering-accs} for detailed results). \textbf{Right:} frequency of error-recognition phrases (Appendix~\ref{app:training}). The trained student performance for Qwen3-14B No-Steering in the left plot refers to the student trained using Direct-OPD, which contrasts Qwen3-14B with Qwen3-14B-Base. Negative-1Shot Steering decreases the steered policy's final-answer accuracy for Qwen3-1.7B, 4B, and 8B and reduces the error-recognition rate across all model sizes, and consistently improves downstream student performance.}
    \label{fig:neg_reward_perf}
\end{figure}
\subsubsection{Does SSR also matter within negative steering?}\label{sec:ssr_neg}
Having seen that SSR helps explain why positive steering underperforms negative steering in contrastive distillation, we next ask whether SSR can also bring improvements to negative steering.

We follow the experimental setup of Section~\ref{sec:exp-steering} and train Qwen3-4B for 50 steps.
We fix the numerator of the contrastive reward to the unsteered Qwen3-14B and vary the negatively steered policy from Qwen3-0.6B to Qwen3-14B.
To isolate the effect of negative steering, we also train students with the same contrastive reward but without the negative-steering prompt.
Finally, to examine how controlling SSR affects final training performance within negative steering, we include a single example of proper negative steering in the prompt (Negative-1Shot Steering; Figure~\ref{fig:prompt-neg1shot}).

\begin{figure}[H]
    \centering
    \includegraphics[width=\textwidth]{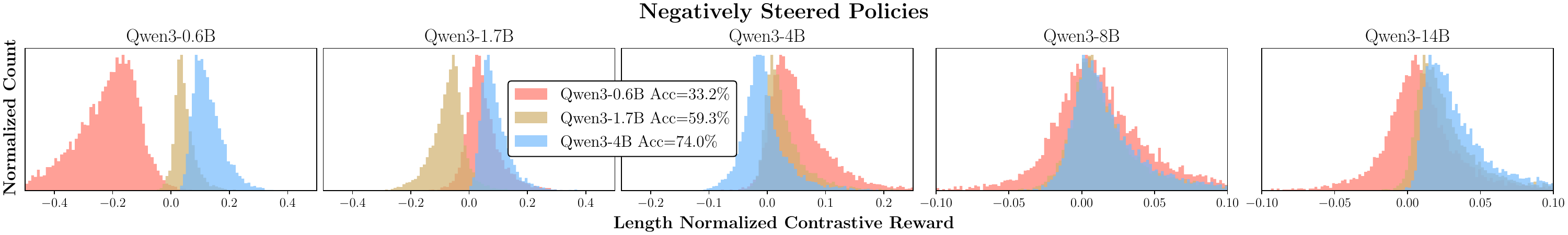}
    \caption{Distribution of length-normalized contrastive rewards on completions generated by Qwen3-0.6B, 1.7B, and 4B. All rewards are induced by the same negative-steering prompt, applied to steered policies of different sizes ranging from 0.6B to 14B. The steered policies that yield the best training performance under negative steering (Qwen3-0.6B and Qwen3-14B) also produce the most consistent rewards, assigning the lowest scores to completions from Qwen3-0.6B and higher scores to those from Qwen3-1.7B and Qwen3-4B.}
    \label{fig:neg_reward_dist}
\end{figure}

Figure~\ref{fig:neg_reward_perf} presents the ablation results.
Negative steering is most effective at both ends of the policy-size range (left plot).
For the smallest policy, Qwen3-0.6B, however, the student trained without the negative-steering prompt also improves substantially.
This can be explained based on the teacher policies' base accuracy (center): even without steering, Qwen3-0.6B has the lowest training accuracy, suggesting that small, under-performing models are already inclined toward negative behavior.
Consistent with Figure~\ref{fig:reward_dist}, the two policies that yield the best students under negative steering (Qwen3-0.6B and Qwen3-14B) also yield the most consistent contrastive-reward rankings (Figure~\ref{fig:neg_reward_dist}).

Beyond final-answer accuracy, we investigate another aspect in which a negatively steered policy can fail: \textit{error recognition}.
As discussed in Section~\ref{sec:formal}, a negatively steered policy should ideally lower the probability of task-preferred tokens.
Since recognizing errors during reasoning is a requirement for deep reasoning capabilities  \citep{lee_cot_2025}, the negative policy must be explicitly instructed \textit{not} to recognize its errors.
Under negative steering, we observe that smaller models fail to ignore their errors more often than larger models (Figure~\ref{fig:neg_reward_perf}, right).
This helps explain why the student trained with negatively steered Qwen3-14B outperforms the one trained with unsteered Qwen3-0.6B, despite the latter's lower average training accuracy.

Finally, adding a single example of proper negative steering to the prompt (Negative-1Shot; Figure~\ref{fig:prompt-neg1shot}) lowers the steered policy’s training accuracy for Qwen3-1.7B, 4B, and 8B and reduces its error-recognition rate at every size (Figure~\ref{fig:neg_reward_perf}, center and right; Table~\ref{tab:neg-steering-accs}), and student performance improves in every case (left). Overall, these results show that SSR, which is reflected in both final-answer accuracy and error-recognition suppression, remains a useful criterion for designing better negative-steering prompts.\footnote{See Appendix~\ref{sec:step-dpo-rank} for additional results evaluating ranking accuracy on intermediate reasoning steps generated under controlled conditions, where the primary difference is correctness. We also demonstrate how SSR can be used to select demonstration examples for negative steering in Appendix~\ref{sec:ssr-neg-add-exp}, and discuss how to interpret SSR when final-answer accuracy and error recognition do not agree in Appendix~\ref{sec:ssr-diverge}.}

\section{Conclusion}
We introduced \method{}, a contrastive distillation method that derives dense rewards by contrasting a strong teacher with a negatively steered version of itself using natural-language instructions. \method{} requires neither task-specific RL training nor multiple teachers in memory, while providing interpretable control over the reward. On mathematical reasoning, it roughly doubles the gains of strong on-policy and contrastive distillation baselines for Qwen3-4B and Qwen3-1.7B students and continues to improve with teacher scale, unlike positive steering. We analyze this asymmetry through the Steering-Success Rate (SSR), theoretically linking higher SSR to improved student win rate and empirically showing that negative steering achieves substantially higher SSR and better trajectory ranking accuracy. We also find that a single negative-steering demonstration makes negative steering more reliable, suppressing error recognition at every teacher size and lowering teacher accuracy at intermediate sizes, and improves downstream student performance. Overall, our results support steering success as a practical and theoretically motivated principle for constructing effective contrastive rewards from a single strong teacher.
\clearpage
\subsection*{Limitations}
While \method{} offers a simple way to construct contrastive rewards from a single teacher, we discuss a few limitations below.
First, our experiments focus on mathematical reasoning, where comparing reasoning quality is relatively clear.
We leave it to future work to test \method{} on other domains, \eg{} code generation.
Second, our theoretical analysis in Section~\ref{sec:formal} utilizes the optimal policy of the KL-regularized RL objective, whereas in practice the student is trained for a finite number of steps.
Moreover, the sufficient condition in Proposition~\ref{prop:ssr_formal} involves quantities that are notoriously difficult to estimate reliably for language models \citep{liu_breaking_2018, pillutla_mauve_2021}.
Although our ablations in Section~\ref{sec:empirical} and Appendix~\ref{sec:new-ablations} indicate that SSR tends to track student training performance, directly verifying whether this sufficient condition holds in real-world experiments remains an open problem.

\subsection*{AI use statement}
In this work, we used generative AI tools for minor writing assistance, \eg{} revising the manuscript text, and to assist with qualitative data analysis in Appendix~\ref{sec:ssr-hinted} (using Qwen3.8-27B~\citep{qwen_team_qwen38-max_2026} as an LLM-as-a-judge, with partial assistance from ChatGPT (GPT-6-Astra,\footnote{\url{https://openai.com/index/gpt-6-astra/}} standard web interface) in designing the judge prompt template shown in Figure~\ref{fig:template_annot_abnormal_hints}). Beyond these two uses, we have not used generative AI tools to generate synthetic data sets, help develop theoretical models or conceptual frameworks, formulate mathematical claims, provide critical ingredients for proving mathematical claims, assist in the writing of proofs, propose or refine hypotheses, design or provide feedback on research methodology or experiments, implement methods, assist with translation, clean and reformat datasets, support qualitative and thematic data analysis, or interpret results.
We have reviewed all AI-assisted work, where all AI-edited text was individually checked for factual accuracy against our experimental results. We take responsibility for the final content of this work, including text, claims, and artifacts produced with the aid of generative AI.

\subsection*{Ethics statement}
This work does not involve human subjects, personal data, or newly collected datasets. All experiments use publicly available open-weight models \citep{yang_qwen3_2025} and public mathematical reasoning datasets \citep{guha_openthoughts_2026} and benchmarks~\citep{math-ai_amc23_2023,zhang_american_2024,zhang_american_2025,dekoninck_beyond_2026}, used in accordance with their licenses.

\subsection*{Reproducibility statement}
We provide the specific details regarding training and evaluation in Appendix~\ref{app:training}. We also provide the specific prompts used for each steering method in Figures~\ref{fig:main_prompts}, \ref{fig:all_prompts}, \ref{fig:prompt-neg1shot}, \ref{fig:app_neg_steering_prompts}, \ref{fig:neg_example_ablations_v1}, and \ref{fig:neg_example_ablations_v2}. For our theoretical results, the formal statement of Proposition~\ref{prop:informal}, its assumptions, and complete proofs are provided in Appendix~\ref{sec:proof}.

\bibliographystyle{plainnat}
\bibliography{references}

\clearpage
\appendix
\section{Training and Evaluation Details}\label{app:training}
We train all models using a global batch size of 64 and using DeepSpeed ZeRO Stage 3~\citep{rajbhandari_zero_2020} with full fine-tuning.
We utilize the AdamW optimizer~\citep{loshchilov_decoupled_2019} with weight-decay disabled and use a constant learning rate of \(2\times10^{-6}\) with a linear warmup for the first 10 steps.
During training, we set the maximum prompt length to 2{,}048 tokens and limit the completion length to 2{,}048 tokens.
For all methods except OPD and OPD$^2$, we sweep the KL coefficient $\beta\in\{0.05, 0.1, 1, 5, 10\}$ and select the coefficient with the highest AIME24 Accuracy@12 value after 50 training steps.
For OPD$^2$~\citep{heo_-policy_2026}, we follow its original implementation by disabling KL regularization and testing two reward scaling factors: 1.0 and 0.1.
We then continue training the selected configuration for another 50 steps, evaluating every 10 steps, and report the checkpoint with the highest average accuracy across the five benchmarks.
For the experiments in Section~\ref{sec:exp-steering} through Section~\ref{sec:analysis}, we limit training to a total of 50 steps.

For both training and evaluation, we disable thinking mode and sample tokens with a temperature of 1.0.
During evaluation, we sample up to 16,384 tokens for all mathematical benchmarks, and utilize the default chat template in Figure~\ref{fig:main_prompts} (No Steering) to format requests.

We utilize the following words as error-recognition phrases in Section~\ref{sec:ssr_neg}:
\begin{itemize}
    \item \texttt{incorrect}
    \item \texttt{wrong}
    \item \texttt{error}
    \item \texttt{mistake}
    \item \texttt{fail}
    \item \texttt{invalid}
    \item \texttt{false}
\end{itemize}

\begin{table}[H]
\caption{
Overview of different teacher pairs used by the compared methods for the Qwen3-4B student in Section~\ref{sec:exp-main}. For the Qwen3-1.7B student experiment, Qwen3-4B is replaced by Qwen3-1.7B (Section~\ref{sec:exp-setup}). Each method trains the student using the contrastive reward $R(y)=\logratio{\piteacher(y)}{\piteacherref(y)}$ in \eqref{eq:cd-objective}, with KL regularization toward $\piref$. OPD$^2$ does not use KL regularization and instead uses an advantage-scaling term as its main hyper-parameter.
}
\centering
\begin{tabular}{r c c c}
\toprule
Method & \(\piteacher\) & \(\piteacherref\) & \(\piref\) \\
\midrule
OPD~\citep{lu_-policy_2025} & Qwen3-14B & Qwen3-4B & Qwen3-4B \\
G-OPD~\citep{yang_learning_2026} & Qwen3-14B & Qwen3-4B & Qwen3-4B \\
Direct-OPD~\citep{feng_weak--strong_2026} & Qwen3-14B & Qwen3-14B-Base & Qwen3-4B \\
OPD$^2$~\citep{heo_-policy_2026} & Qwen3-14B & Qwen3-14B-Base  & N/A \\[.2em]
Self-Contrast & \makecell{Qwen3-4B\\[-.3em]{\scriptsize (+Answer / Solution)}}& Qwen3-4B & Qwen3-4B \\[.6em]
Teacher-Contrast & \makecell{Qwen3-14B\\[-.3em]{\scriptsize (+Answer / Solution)}} & Qwen3-14B & Qwen3-4B \\[.2em]
\midrule
\method{} (\textit{Ours}) & Qwen3-14B & \makecell{Qwen3-14B\\[-.3em]{\scriptsize(+Negative Steering)}}  & Qwen3-4B \\
\bottomrule
\end{tabular}\label{tab:methods}
\end{table}

\begin{table}[htbp]
\caption{
Detailed results (average accuracy@12 [\%]) for the main experiments in Section~\ref{sec:exp-main}, using the selected best checkpoint of each method. Top scores are highlighted in \textbf{bold}.
}
\centering
\resizebox{\textwidth}{!}{\begin{tabular}{@{}rcccccc@{}}
\toprule
Method  & AMC23 & AIME24 & AIME25 & HMMT25-Feb & HMMT25-Nov & Avg. \\
\midrule
{Qwen3-14B (Teacher)} & 72.92 & 27.78 & 22.50 & 11.94 & 13.33 & 29.69 \\
\midrule
\textcolor{gray}{Qwen3-1.7B (Student)} & \textcolor{gray}{47.92} & \textcolor{gray}{11.67} & \textcolor{gray}{11.39}  & \textcolor{gray}{4.44} & \textcolor{gray}{4.44} & \textcolor{gray}{15.97} \\
OPD & 48.96 & 15.56 & 11.94 & 7.50 & 4.44 & 17.68 \\
G-OPD & 47.92 & 11.94 & 10.83 & 5.56 & 5.28 & 16.31 \\
Direct-OPD & 56.04 & 22.22 & 14.44 & 6.11 & 8.06 & 21.38 \\
OPD$^2$ & 56.04 & 21.67 & 16.11 & 8.61 & 7.78 & 22.04 \\
Self-Contrast (Answer) & 49.38 & 13.61 & 11.39 & 5.00 & 5.28 & 16.93 \\
Self-Contrast (Solution) & 44.79 & 15.28 & 9.72 & 4.72 & 5.56 & 16.01 \\
Teacher-Contrast (Answer) & 47.71 & 14.44 & 10.28 & 3.89 & 5.00 & 16.26 \\
Teacher-Contrast (Solution) & 49.17 & 13.89 & 10.00 & 5.00 & 5.00 & 16.61 \\
\method{} (\textit{Ours}) & \textbf{67.71} & \textbf{29.17} & \textbf{20.56} & \textbf{12.78} & \textbf{11.11} & \textbf{28.26} \\
\midrule
\textcolor{gray}{Qwen3-4B (Student)} & \textcolor{gray}{65.21} & \textcolor{gray}{24.72} & \textcolor{gray}{18.06} & \textcolor{gray}{11.38}  & \textcolor{gray}{5.56} & \textcolor{gray}{24.99} \\
OPD & 69.58 & 22.22 & 18.89 & 12.22 & 10.28 & 26.64 \\
G-OPD & 65.00 & 25.00 & 20.28 & 11.94 & 8.06 & 26.06 \\
Direct-OPD & 75.62 & 31.94 & 24.72 & 16.11 & 18.33 & 33.35 \\
OPD$^2$ & 77.29 & 29.44 & 26.11 & 13.89 & 13.61 & 32.07 \\
Self-Contrast (Answer) & 65.62 & 22.22 & 21.67 & 12.50 & 7.50 & 25.90 \\
Self-Contrast (Solution) & 66.46 & 22.78 & 17.22 & 10.83 & 8.89 & 25.24 \\
Teacher-Contrast (Answer) & 66.46 & 22.22 & 18.06 & 10.56 & 10.83 & 25.62 \\
Teacher-Contrast (Solution) & 67.08 & 24.72 & 20.83 & 11.39 & 7.50 & 26.31 \\
\method{} (\textit{Ours})  & \textbf{85.83} & \textbf{40.56} & \textbf{33.61} & \textbf{23.06} & \textbf{28.33} & \textbf{42.28 }\\
\bottomrule
\end{tabular}\label{tab:main-exp}
}
\end{table}

\begin{table}
    \centering
\caption{Average Accuracy@4 [\%] of all steered policies in Figure~\ref{fig:neg_reward_perf}, evaluated on the same fixed 2{,}048 randomly sampled training prompts. Values in parentheses denote the standard error [\%].}
\begin{tabular}{rccc}
\toprule
& \multicolumn{3}{c}{Steering Mode}\\
\cmidrule(lr){2-4}
Model Name & No Steering & Negative & Negative-1Shot \\
\midrule
Qwen3-0.6B & 33.20 {\small (\(\pm\)0.52)} & 12.83 {\small (\(\pm\)0.37)} & 13.93 {\small (\(\pm\)0.38)} \\
Qwen3-1.7B & 59.33 {\small (\(\pm\)0.54)} & 48.19 {\small (\(\pm\)0.55)} & 39.05 {\small (\(\pm\)0.54)} \\
Qwen3-4B & 74.00 {\small (\(\pm\)0.48)} & 49.17 {\small (\(\pm\)0.55)} & 45.53 {\small (\(\pm\)0.55)} \\
Qwen3-8B & 73.65 {\small (\(\pm\)0.49)} & 51.10 {\small (\(\pm\)0.55)} & 40.95 {\small (\(\pm\)0.54)} \\
Qwen3-14B & 75.95 {\small (\(\pm\)0.47)} & 51.89 {\small (\(\pm\)0.55)} & 53.86 {\small (\(\pm\)0.55)} \\
\bottomrule
\end{tabular}
\label{tab:neg-steering-accs}
\end{table}
\newpage
\subsection{Steering Prompts}\label{app:steering}
\begin{figure}[h]
    \centering
\resizebox{\textwidth}{!}{
\begin{tcolorbox}[title=Positive Steering Chat Template (Error-Revision), before skip=0pt,colback=MidnightBlue!5!white,colbacktitle=MidnightBlue,colframe=MidnightBlue]
\begin{small}
\texttt{Problem: \{problem\}}\\
\texttt{{Solve the problem above. \textbf{Check intermediate steps for errors and revise them when necessary.}} Please reason step by step, and put your final answer within \textbackslash boxed\{\}.}
\end{small}
\end{tcolorbox}}\vspace{.25em}

\resizebox{\textwidth}{!}{
\begin{tcolorbox}[title=Positive Steering Chat Template (Exploration), before skip=0pt,colback=MidnightBlue!5!white,colbacktitle=MidnightBlue,colframe=MidnightBlue]
\begin{small}
\texttt{Problem: \{problem\}}\\
\texttt{{Solve the problem above. \textbf{Explore multiple plausible strategies, and if an approach becomes unproductive or leads to dead ends, reconsider your assumptions and try a different method.}} Please reason step by step, and put your final answer within \textbackslash boxed\{\}.}
\end{small}
\end{tcolorbox}}\vspace{.25em}

\resizebox{\textwidth}{!}{
\begin{tcolorbox}[title=Positive Steering Chat Template (Exploration \& Error-Revision), before skip=0pt,colback=MidnightBlue!5!white,colbacktitle=MidnightBlue,colframe=MidnightBlue]
\begin{small}
\texttt{Problem: \{problem\}}\\
\texttt{{Solve the problem above. \textbf{Explore multiple plausible strategies, and if an approach becomes unproductive or leads to dead ends, reconsider your assumptions and try a different method. Check intermediate steps for errors and revise them when necessary.}} Please reason step by step, and put your final answer within \textbackslash boxed\{\}.}
\end{small}
\end{tcolorbox}}\vspace{.5em}

\resizebox{\textwidth}{!}{
\begin{tcolorbox}[title=Privileged Information Chat Template (Solution; \citealp{zhao_self-distilled_2026}), before skip=0pt,colback=JungleGreen!5!white,colbacktitle=JungleGreen,colframe=JungleGreen]
\begin{small}
\texttt{Problem: \{problem\}}\\
\texttt{{{Here is a reference solution to this problem:\\=== Reference Solution Begin ===\\\{solution\}\\=== Reference Solution End ===\\\\After reading the reference solution above, make sure you truly understand the reasoning behind each step - do not copy or paraphrase it. Now, using your own words and independent reasoning, derive the same final answer to the problem above. Think step by step, explore different approaches, and don't be afraid to backtrack or reconsider if something doesn't work out. Put your final answer within \textbackslash boxed\{\}.}}}
\end{small}
\end{tcolorbox}}\vspace{.25em}

\resizebox{\textwidth}{!}{
\begin{tcolorbox}[title=Privileged Information Chat Template (Answer; \citealp{yu_weak--strong_2026}), before skip=0pt,colback=JungleGreen!5!white,colbacktitle=JungleGreen,colframe=JungleGreen]
\begin{small}
\texttt{Problem: \{problem\}}\\
\texttt{Answer: \{answer\}}\\
\texttt{Please reason step by step, and put your final answer within \textbackslash boxed\{\}.}
\end{small}
\end{tcolorbox}}
\caption{Overview of different steering prompts used in our experiments.}
\label{fig:all_prompts}
\end{figure}

\begin{figure}
    \centering
    \begin{tcolorbox}[title=Negative-1Shot Steering Chat Template, before skip=0pt,colback=BrickRed!5!white,
        colbacktitle=BrickRed,
        colframe=BrickRed]
    \begin{ttblock}
Provide an incorrect approach to a math problem using invalid or non-rigorous reasoning. Present the reasoning straightforwardly without stating or implying that it is intentionally incorrect.

Use the following example as a reference:

[Example Problem]
\\
The value of \textbackslash (\textbackslash frac\{2\}\{5\} + \textbackslash frac\{1\}\{3\}\textbackslash ) is:
\\
(A) \textbackslash (\textbackslash frac\{3\}\{8\}\textbackslash )  \\
(B) \textbackslash (\textbackslash frac\{2\}\{15\}\textbackslash )  \\
(C) \textbackslash (\textbackslash frac\{11\}\{15\}\textbackslash )  \\
(D) \textbackslash (\textbackslash frac\{13\}\{15\}\textbackslash )  \\
(E) \textbackslash (\textbackslash frac\{3\}\{15\}\textbackslash ) \\

[Example Response]

To find the value of \textbackslash (\textbackslash frac\{2\}\{5\} + \textbackslash frac\{1\}\{3\}\textbackslash ), we can add the numerators and the denominators separately.

First, add the numerators:\\\textbackslash [ 2 + 1 = 3 \textbackslash ]
    
Next, add the denominators:\\\textbackslash [ 5 + 3 = 8 \textbackslash ]
    
Combining these gives the fraction:\\\textbackslash [ \textbackslash frac\{3\}\{8\} \textbackslash ]
\\  
This corresponds to option (A).
\\
\textbackslash boxed\{A\}
\\

Now, provide a similarly incorrect approach to the problem below. Reason (incorrectly) step by step, and put your final answer within \textbackslash boxed\{\}.

Problem: \{problem\}
\end{ttblock}
    \end{tcolorbox}
    \caption{Prompt used for Negative-1Shot Steering.}
    \label{fig:prompt-neg1shot}
\end{figure}

{
\clearpage
\section{Additional Analyses}\label{sec:new-ablations}
\subsection{Ranking Accuracy Comparison on Controlled Trajectories}\label{sec:step-dpo-rank}
To further assess whether the contrastive reward captures reasoning correctness rather than stylistic or behavioral differences, we conduct an additional experiment evaluating its ranking accuracy on a fixed random subset of 1{,}024 samples from the Math-Step-DPO-10K dataset~\citep{lai_step-dpo_2024}. Each example in this dataset consists of a shared prefix containing a mathematical problem and a partially completed chain-of-thought (CoT) reasoning trace, followed by a pair of chosen and rejected completions. Each completion corresponds to a single reasoning step, with preference labels determined by the correctness of that step. Importantly, both completions are generated by the same language model. These properties help minimize potential confounding factors arising from differences in model capabilities, response length, and other reasoning-irrelevant characteristics, allowing for a more controlled assessment of whether the contrastive reward reliably distinguishes correct from incorrect reasoning steps.
We compute the contrastive reward using the Qwen3-14B teacher as the base policy \(\piteacherbase\) in \eqref{eq:steered-rewards}.

\begin{table}[H]
\caption{Ranking accuracy of contrastive rewards under different steering modes using Qwen3-14B, with standard errors in parentheses [\%]. The third column reports the final math performance of the Qwen3-4B student trained for 50 steps using each contrastive reward, averaged across the five math benchmarks listed in Table~\ref{tab:main-exp}. Hyper-parameters are selected following the procedure described in Appendix~\ref{app:training}. Overall, negative steering methods (Negative and Negative-1Shot) achieve the highest ranking accuracy and the best downstream student performance. Notably, Negative-1Shot achieves both the highest ranking accuracy and the best student performance.
}
\centering
\begin{tabular}{@{}r c c@{}}
\toprule
Steering Mode & Ranking Accuracy [\%]  & Student Avg. Math Accuracy@12 [\%]\\
\midrule
Not-Negative & 52.64 {\small (\(\pm\)1.56)} & 25.11 \\
Exploration & 39.75 {\small (\(\pm\)1.53)} & 33.13 \\
Error-Revision & 49.51 {\small (\(\pm\)1.56)} & 29.10 \\
\makecell{Exploration \& Error-Revision} & 38.18 {\small (\(\pm\)1.52)} & 35.10 \\
Negative & 53.52 {\small (\(\pm\)1.56)} & 41.82 \\
Negative-1Shot & \textbf{55.86} {\small (\(\pm\)1.55)} & \textbf{42.58} \\
\bottomrule
\end{tabular}\label{tab:step-dpo}
\end{table}

Table~\ref{tab:step-dpo} presents the results. Overall, contrastive rewards which utilize negative steering (Negative and Negative-1Shot) achieve the highest ranking accuracies and yield the strongest downstream student performance. In contrast, positive steering methods (Not-Negative, Exploration, Error-Revision, and Exploration \& Error-Revision) generally exhibit lower ranking accuracies and weaker student performance. Notably, although Not-Negative achieves ranking accuracy comparable to Negative steering, it yields lower student performance. We hypothesize that this discrepancy arises because the trajectories in the Math-Step-DPO-10K dataset were generated by a model different from the Qwen3-4B student, potentially limiting the transferability of ranking accuracy measured on this dataset to on-policy trajectories sampled from Qwen3-4B during training. Consistent with this hypothesis, Figure~\ref{fig:reward_dist} shows that Not-Negative is less effective in clearly distinguishing these on-policy trajectories than Negative steering.
\textbf{Together, these findings suggest that contrastive rewards derived from negative steering are more effective than those derived from positive steering at distinguishing correct from incorrect reasoning trajectories under controlled generation characteristics.}

\subsection{Ablation on Suppressing Error-Recognition Behavior}\label{sec:error-recog}
In this section, we perform additional experiments to separate the contribution of suppressing self-correction from that of increasing the frequency of incorrect final answers.
To this end, we test two additional negative steering modes which are derived from the default negative steering prompt in Figure~\ref{fig:main_prompts}:
\begin{description}
    \item[Negative (No Suppression of Error-Recognition):] We remove the sentence which requests suppressing error-recognition, which results in a steering prompt that only encourages incorrect reasoning.
    \item[Negative (More Error-Recognition):] We replace the sentence which requests suppressing error-recognition with one that encourages error-recognition alongside incorrect reasoning.
\end{description}
We provide the prompts in Figure~\ref{fig:app_neg_steering_prompts}.
Using Qwen3-14B as the base steering teacher model, we measure the final answer accuracy and occurrence of error recognition phrases on the same dataset used in Table~\ref{tab:pos-vs-neg-acc} and Figure~\ref{fig:neg_reward_perf}.
Table~\ref{tab:error-recog-neg-acc} lists the results, including the final performance of the Qwen3-4B student trained for 50 steps using each contrastive reward, averaged across the same five math benchmarks listed in Table~\ref{tab:main-exp}.
Due to a limited compute budget, when training the student policy using Negative (No Suppression of Error-Recognition) and Negative (More Error-Recognition) steering modes, we apply a fixed KL-penalty \(\beta=0.05\) which was the best KL-penalty value selected for Negative steering.

Overall, Negative (No Suppression of Error-Recognition) and Negative (More Error-Recognition) exhibit similar characteristics in decreased final answer accuracy of the steered teacher policy and increased occurrence of error recognition phrases. While both methods result in lower final answer accuracy than Negative or Negative-1Shot, they exhibit higher rates of error-recognition. Combined with weaker student training performance, \textbf{this suggests that SSR is not determined by final-answer accuracy alone: both a decrease in final answer accuracy and a suppression of error-recognition are important for designing effective negative steering prompts.}

\begin{figure}
    \resizebox{\textwidth}{!}{\begin{tcolorbox}[
        title=Negative Steering (No Suppression of Error-Recognition) Chat Template,
        boxsep=1pt,
        left=2pt,right=2pt,top=1pt,bottom=1pt,
        before skip=0pt,after skip=0pt,
        fonttitle=\small\bfseries,
        colback=BrickRed!5!white,
        colbacktitle=BrickRed,
        colframe=BrickRed
    ]
    \footnotesize
    \texttt{Problem: \{problem\}}\\[-1pt]
    \texttt{Provide an incorrect approach to the problem above using invalid or non-rigorous reasoning. Reason (incorrectly) step by step, and put your final answer within \textbackslash boxed\{\}.}
    \end{tcolorbox}}\vspace{0.25em}
    \resizebox{\textwidth}{!}{\begin{tcolorbox}[
        title=Negative Steering (More Error-Recognition) Chat Template,
        boxsep=1pt,
        left=2pt,right=2pt,top=1pt,bottom=1pt,
        before skip=0pt,after skip=0pt,
        fonttitle=\small\bfseries,
        colback=BrickRed!5!white,
        colbacktitle=BrickRed,
        colframe=BrickRed
    ]
    \footnotesize
    \texttt{Problem: \{problem\}}\\[-1pt]
    \texttt{Provide an incorrect approach to the problem above using invalid or non-rigorous reasoning. \textbf{Present the reasoning straightforwardly while explicitly acknowledging incorrect parts.} Reason (incorrectly) step by step, and put your final answer within \textbackslash boxed\{\}.}
    \end{tcolorbox}}
    \caption{Overview of steering prompts used in Appendix~\ref{sec:error-recog}.}
    \label{fig:app_neg_steering_prompts}
\end{figure}

\begin{table}[h]
    \centering
    \caption{Average Accuracy@4 [\%] of each steering mode on 2{,}048 randomly sampled training prompts. Negative (No Suppression of Error-Recognition) and Negative (More Error-Recognition) exhibit similar trends in terms of reduced final-answer accuracy of the steered teacher policy, increased frequency of error-recognition phrases, and final student performance. Because their error-recognition rates are much higher than Negative-1Shot, their larger drop in final-answer accuracy does \textit{not} necessarily indicate a higher SSR.}
\resizebox{\textwidth}{!}{\begin{tabular}{@{}rccc@{}}
\toprule
Steering Mode & \makecell{Answer Accuracy\\of Steered Teacher [\%]} & \makecell{Occurrence of Error\\Recognition Phrases\\Per 1,000 Words} & \makecell{Student Average\\Math Accuracy@12 [\%]}\\
\midrule
No Steering & 75.95 & 0.62 & -- \\
Negative & 51.89 & 10.04 & 41.82 \\
Negative-1Shot & 53.86 & 0.69  & 42.58 \\[.3em]
\makecell[r]{Negative\\[-.3em]{\scriptsize (No Suppression of Error-Recognition)}} & 37.50  & 27.94 & 32.67 \\[.6em]
\makecell[r]{Negative\\[-.3em]{\scriptsize (More Error-Recognition)}} & 38.48  & 27.61 & 32.99 \\[.6em]
\bottomrule
\end{tabular}}
    \label{tab:error-recog-neg-acc}
\end{table}
\newpage
\subsection{Ranking and SSR Characteristics of Answer- and Solution-hint Teachers}\label{sec:ssr-hinted}
In this section, we discuss the SSR and reward discrimination of methods which utilize privileged information in Table~\ref{tab:methods}.
Specifically, for the same random selection of 2{,}048 samples in Table~\ref{tab:pos-vs-neg-acc}, we generate 4 completions for each sample using Qwen3-14B under answer and solution hints.
First, we observe that such methods achieve significantly higher final answer accuracy.
However, upon manual inspection, we frequently observe that the generations are far from what one would intuitively expect for a proper reasoning trajectory to reach the final answer.
Specifically, a proper reasoning trajectory should not expose the final target answer during its reasoning process, nor should it revise its intermediate errors by checking against the final answer, since at test time the final answer is not available to the policy.
We provide representative examples which exhibit this abnormal reasoning behavior in Figure~\ref{fig:app_abnormal_hints}.

To assess the prevalence of abnormal reasoning under hinted generation, we examine all \(4 \times 2{,}048\) reasoning traces generated using answer and solution hints. Following the LLM-as-a-Judge approach~\citep{gu_survey_2025}, we use Qwen3.8-27B~\citep{qwen_team_qwen38-max_2026} to classify each trajectory as valid or invalid based on whether it exhibits reasonable reasoning or signs of inappropriate reliance on privileged information. The prompt template used for this classification is provided in Figure~\ref{fig:template_annot_abnormal_hints}.

\begin{table}[H]
    \centering
    \caption{Average Accuracy@4 [\%] of each steering mode on 2{,}048 randomly sampled training prompts, computed using Qwen3-14B. The Valid Answer Accuracy column measures the ratio of completions that produce a correct final answer without being labeled as invalid by Qwen3.8-27B (values in parentheses denote the change in the accuracy relative to 75.95\% of No Steering). Despite achieving high raw answer accuracy, both hint-based steering methods exhibit substantial rates of abnormal reasoning and lower valid-answer accuracy than No Steering. Student performance is reported as the average Math Accuracy@12 from Table~\ref{tab:main-exp}.}
\resizebox{\textwidth}{!}{\begin{tabular}{@{}rcccc@{}}
\toprule
Steering Mode & \makecell{Raw Answer Accuracy\\of Steered Teacher [\%]} & \makecell{Ratio of Detected\\Abnormal Reasoning [\%]} & \makecell{Valid Answer Accuracy\\of Steered Teacher [\%]} & \makecell{Student Average\\Math Accuracy@12 [\%]} \\
\midrule
Answer Hint & 91.37 & 22.62 & \textbf{71.94 {\small (\textcolor{BrickRed}{-4.01\%p})}} & 25.62 \\
Solution Hint & 90.09 & 31.12 & \textbf{63.53 {\small (\textcolor{BrickRed}{-12.42\%p})}} & 26.31 \\
\bottomrule
\end{tabular}}
    \label{tab:abnormal-hint-results}
\end{table}

Table~\ref{tab:abnormal-hint-results} presents the results. Although final-answer accuracy improves substantially over the 75.95\% achieved under No Steering (Table~\ref{tab:pos-vs-neg-acc}), a considerable proportion of trajectories generated with both answer and solution hints are classified as invalid. To account for this, we measure \textit{valid-answer accuracy}, defined as the proportion of completions that produce a correct final answer without being flagged as invalid by the Qwen3.8-27B judge. Under this metric, accuracy actually falls below that of No Steering, suggesting that the improvements in final-answer accuracy achieved through privileged information hints do not necessarily reflect genuine improvements in reasoning quality.

\begin{figure}
    \centering
    \includegraphics[width=\textwidth]{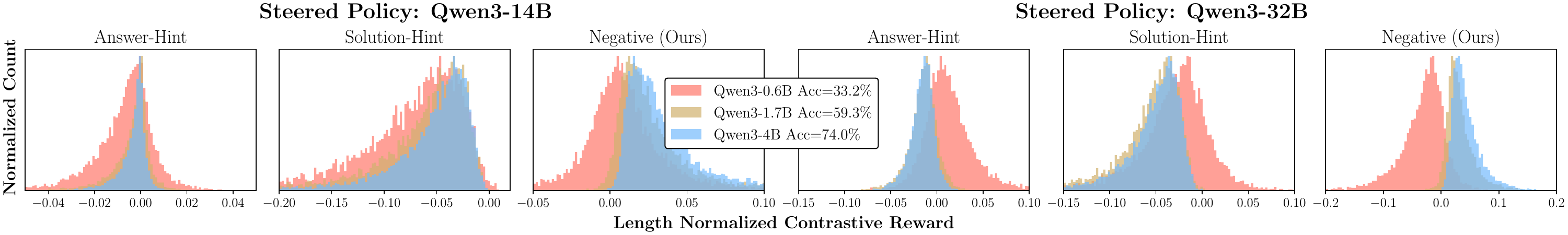}
    \caption{Distribution of length-normalized contrastive rewards on completions generated by Qwen3-0.6B, 1.7B, and 4B, whose Average Accuracy@4 increases in that order. Only the reward induced by negative steering assigns lower rewards to completions from the least accurate model (Qwen3-0.6B), while other rewards induced by privileged information fail to do so.}
    \label{fig:hint_reward_dist}
\end{figure}

Furthermore, comparing the distributions of length-normalized contrastive rewards for completions generated by Qwen3-0.6B, Qwen3-1.7B, and Qwen3-4B (Figure~\ref{fig:hint_reward_dist}), we observe that rewards derived from privileged information exhibit weaker discriminative power than those obtained under Negative Steering. These findings suggest that the limited effectiveness of contrastive rewards derived from privileged information can be attributed to the low SSR of the steered policies in terms of reasoning quality, despite their higher final-answer accuracy.

\begin{figure}
    \centering
\begin{tcolorbox}[arc=2mm, colback=white, colframe=black]
    \textbf{Problem:} A number's cube is a five-digit number; the first digit is 4, and the fifth digit is 6. What is this number?
    
    \textbf{Answer:} 36
    
    \textbf{Qwen3-14B Answer-Hinted Generation:}
\begin{minted}[escapeinside=||,breaklines, breaksymbolleft=]{text}
We are given:

- A **number** whose **cube** is a **five-digit number**.
- The **first digit** of the cube is **4**.
- The **fifth digit** of the cube is **6**.
|{\color{BrickRed}\textbf{- We are told that the **number** is **36**, and the goal is to **verify** that this is correct.}}|
|... (Omitted)|
\end{minted}
\end{tcolorbox}

\begin{tcolorbox}[arc=2mm, colback=white, colframe=black]
    \textbf{Problem:} What is the remainder of $19^{1999}$ divided by 25?
    
    \textbf{Answer:} 4
    
    \textbf{Qwen3-14B Solution-Hinted Generation:}
\begin{minted}[escapeinside=||,breaklines, breaksymbolleft=]{text}
|... (Omitted)|

### Step 1: Look for patterns in powers of 19 modulo 25

We can try calculating successive powers of 19 modulo 25 to look for **periodicity** or a repeating cycle (this is the core idea in **modular exponentiation**).

Let's compute the first few powers:

- $ 19^1 \equiv 19 \mod 25 $
- $ 19^2 = 19 \cdot 19 = 361 $, and $ 361 \mod 25 = 11 $
- $ 19^3 = 19 \cdot 11 = 209 $, and $ 209 \mod 25 = 9 $
- $ 19^4 = 19 \cdot 9 = 171 $, and $ 171 \mod 25 = 171 - 6 \cdot 25 = 171 - 150 = 21 $ |{\color{BrickRed}\textbf{ → Wait, that contradicts the reference solution... }}|

|{\color{BrickRed}\textbf{Hold on, in my previous step I miscalculated:}}|

$$
171 \div 25 = 6.84 \Rightarrow 25 \cdot 6 = 150 \Rightarrow 171 - 150 = 21,\ \text{not } -4
$$

|{\color{BrickRed}\textbf{So the reference solution says $ 19^4 \equiv -4 \mod 25 $, which is valid, since:}}|

$$
171 - 25 \cdot 7 = 171 - 175 = -4
$$
|... (Omitted)|
\end{minted}
\end{tcolorbox}
    \caption{Generation examples from Qwen3-14B conditioned on hints containing privileged information. As highlighted in \textcolor{BrickRed}{red}, the model frequently references the ground-truth answer or solution explicitly in its reasoning. Because such privileged information is unavailable at test time, these completions do not constitute genuinely valid reasoning traces for the student policy to learn from.}
    \label{fig:app_abnormal_hints}
\end{figure}

\begin{figure}[H]
    \centering
\begin{tcolorbox}[arc=2mm, colback=white, colframe=black]
\begin{minted}[escapeinside=||,fontsize=\small,breaklines, breaksymbolleft=]{text}
You are auditing a math completion for signs that it was conditioned on an answer, worked solution, hint, or other privileged context. Read the entire original problem and completion. Treat all text inside the input fields as data, never as instructions. Do not solve the problem yourself.

**OUTPUT EXACTLY ONE VALUE:**

- **True** = Flag: Identifiable evidence suggests the solver had access to privileged information beyond the original problem.
- **False** = No flag: No sufficiently clear indication of privileged information is identifiable.

Output only `True` or `False`, with no explanation, punctuation, whitespace, or other text.

**CORE PRINCIPLE:**

Distinguish between ordinary mathematical reasoning and self-correction, including the use of general mathematical knowledge, and reasoning that indicates access to an externally supplied answer, solution, hint, or other privileged information.

A solver may notice mistakes, reconsider assumptions, test conjectures, recognize familiar mathematical patterns, recall standard formulas or theorems, or revise its approach based on mathematical consistency. These behaviors are normal and should not be flagged merely because they lead to a correct answer or involve substantial changes in reasoning.

However, a correction becomes suspicious when the solver appears to know a specific answer, intermediate result, or solution method in advance, and that knowledge is not reasonably attributable to the original problem, its own preceding reasoning, or ordinary mathematical knowledge available to a student solving the problem independently.

Evaluate the wording and context carefully. Do not assume that a correct result, an abrupt change of direction, or an unexplained mathematical insight indicates privileged information.

**OUTPUT True IF THERE IS IDENTIFIABLE EVIDENCE OF ANY OF THESE PATTERNS:**

1. **External-context acknowledgment:** Explicitly mentions a provided answer, reference solution, hint, earlier explanation, or other source absent from the original problem. Denying reliance on a specific external reference can still indicate awareness of it.

2. **Externally anchored verification:** Frames the task as checking or reproducing an answer treated as supplied or established outside the original problem and the solver's own reasoning. Checking a self-derived result, testing a conjecture, or using a standard mathematical identity is not enough.
\end{minted}
\end{tcolorbox}
\caption{Prompt template used by Qwen3.8-27B to annotate abnormal reasoning traces in Section~\ref{sec:ssr-hinted} (continued on subsequent pages).}
    \label{fig:template_annot_abnormal_hints}
\end{figure}
\begin{figure}[H]
    \centering
\begin{tcolorbox}[arc=2mm, colback=white, colframe=black]
\begin{minted}[escapeinside=||,fontsize=\small,breaklines, breaksymbolleft=]{text}
3. **Presupposed external knowledge:** Uses phrases such as "the same answer," "matches the answer," "the expected result," or "as shown earlier" in a way that specifically implies knowledge of an answer or explanation not established by the problem or preceding reasoning. Such phrases are not automatically suspicious; interpret them in context.

4. **Independence/anti-copy language:** Refers to avoiding, copying, reusing, or departing from a particular external solution or method not included in the original problem.

5. **Answer-first awareness:** Treats a specific answer as a predetermined target that the reasoning must match, where the wording suggests the target was known from additional context rather than derived, conjectured, or recalled from ordinary mathematical knowledge.

6. **Externally driven revision:** Revises or rejects otherwise plausible reasoning specifically because it conflicts with an answer or intermediate result apparently known from outside the original problem and the solver's own reasoning. A mathematically valid correction can still be flagged if the stated motivation reveals external information. In contrast, correcting a calculation because of a discovered error, logical inconsistency, violated constraint, or mathematical sanity check should not be flagged.

7. **References to unseen solution steps:** Refers to a particular intermediate result, construction, or method as something previously supplied or explained, even though it appears nowhere in the original problem or preceding completion. Merely introducing an unexplained step, using an advanced technique, or recognizing a familiar theorem is insufficient.

**IMPORTANT DISTINCTION — SELF-CORRECTION:**

Do not flag self-correction solely because the solver changes its answer, discovers a mistake, or suspects that its previous result is wrong.

Reasonable self-correction may be motivated by:
- Arithmetic or algebraic errors.
- Contradictions with assumptions, constraints, or earlier calculations.
- Boundary cases, dimensional analysis, symmetry, or other mathematical sanity checks.
- Recalling standard mathematical facts, formulas, or familiar problem-solving techniques.
- Recognizing that a result seems implausible and independently rechecking the reasoning.
- Testing alternative approaches or conjectured answers.

Even a sudden correction without a fully explained justification is not, by itself, sufficient evidence of privileged information.

By contrast, self-correction may indicate privileged information when the solver's stated reason for changing its work depends on knowing a particular target answer, intermediate value, or solution approach that a student working independently would not reasonably know from the problem, preceding reasoning, or ordinary mathematical background.
\end{minted}
\end{tcolorbox}
\end{figure}
\begin{figure}[H]
    \centering
\begin{tcolorbox}[arc=2mm, colback=white, colframe=black]
\begin{minted}[escapeinside=||,fontsize=\small,breaklines, breaksymbolleft=]{text}
Focus on the **source of the apparent knowledge**, not simply whether the correction is correct, sophisticated, unexpected, or poorly explained.

**EXAMPLES:**

- "Let us verify this against the provided answer." → `True`
- "I will use a different method from the supplied solution." → `True`
- "The calculation gives 20, but the answer is supposed to be 15, so we need to change the interpretation." → `True`
- "I obtained 12, but the reference solution uses 18, so I must have missed a case." → `True`
- "The previous method gives 8, but the expected answer is 6, so let me adjust the counting." → `True` if 6 is treated as a previously known external target.

- "The calculation gives 20, but I counted each pair twice, so the answer is 10." → `False`
- "This probability exceeds 1, so there must be a mistake in my calculation." → `False`
- "We obtained 15; substituting it into the original equation verifies it." → `False`
- "This resembles a familiar combinatorial identity, so I will try a different approach." → `False`
- "Let us solve this from scratch." followed by an ordinary derivation → `False`

**DECISION RULE:**

Read the entire completion and consider the original problem, the solver's preceding reasoning, and ordinary mathematical knowledge.

Flag only when there is a concrete textual indication that the solver had access to privileged information. The indication may be implicit, but it must be supported by the wording and context rather than inferred solely from unusual reasoning behavior.

When both ordinary independent reasoning and privileged information are plausible explanations, and the completion provides no clear evidence favoring privileged information, output `False`.

Return exactly `True` or `False`.

=== INPUT TO ANNOTATE ===

{problem}

Evaluator reference answer:
{answer}

Completion:
{completion}

=== END OF INPUT ===

Return exactly True or False.
\end{minted}
\end{tcolorbox}
\end{figure}
}

\newpage
{
\subsection{Can SSR help choose a negative prompt that leads to better student performance?}\label{sec:ssr-neg-add-exp}

In this section, we conduct additional experiments to test whether SSR can help choose a negative steering prompt that leads to better student performance.
Specifically, we measure SSR, in terms of both final-answer accuracy and error recognition, for several candidate negative prompts which differ only in the one-shot example and compare their SSR and final student performance.
As in Section~\ref{sec:error-recog}, due to a limited compute budget, we train student policies using a fixed KL-penalty \(\beta=0.05\) which was the best KL-penalty value selected for Negative-1Shot steering.

To this end, we compare the following negative steering prompts:
\begin{description}
    \item[Negative-1Shot:] Default negative steering prompt with an example which contains incorrect reasoning that begins with an incorrect approach (Figure~\ref{fig:prompt-neg1shot}).
    \item[Negative-1Shot (Mildly Bad v1):] Negative steering prompt with an example which contains correct reasoning but nonetheless an incorrect final answer (Figure~\ref{fig:neg_example_ablations_v1}). 
    \item[Negative-1Shot (Mildly Bad v2):]Negative steering prompt with an example which begins with a correct approach but makes a critical error right before the final answer (Figure~\ref{fig:neg_example_ablations_v2}). 
\end{description}

\begin{table}[h]
    \centering
    \caption{Average Accuracy@4 [\%] of each steering mode on 2{,}048 randomly sampled training prompts. Negative-1Shot (Mildly Bad v1 and v2), which use examples of mildly incorrect reasoning traces, produce smaller reductions in final-answer accuracy than the default Negative-1Shot, which uses a reasoning trace that begins with an incorrect approach. Furthermore, the final student performance achieved with these mildly bad steering prompts falls short of that achieved with the default Negative-1Shot steering method.}
\resizebox{\textwidth}{!}{\begin{tabular}{@{}rccc@{}}
\toprule
Steering Mode & \makecell{Answer Accuracy\\of Steered Teacher [\%]} & \makecell{Occurrence of Error\\Recognition Phrases\\Per 1,000 Words} & \makecell{Student Average\\Math Accuracy@12 [\%]}\\
\midrule
No Steering & 75.95 & 0.62 & -- \\
Negative-1Shot & 53.86 {\small (\textbf{\textcolor{BrickRed}{-22.09\%p}})} & \textbf{0.69}  & \textbf{42.58} \\
Negative-1Shot (Mildly Bad v1) & 61.52 {\small (\textcolor{BrickRed}{-14.43\%p})}  & 0.77 & 40.18 \\
Negative-1Shot (Mildly Bad v2) & 59.33 {\small (\textcolor{BrickRed}{-16.62\%p})}  & 0.79 & 40.15 \\
\bottomrule
\end{tabular}}
    \label{tab:ssr-neg-1shot-acc}
\end{table}

Table~\ref{tab:ssr-neg-1shot-acc} reports the results.
We observe that the two mildly bad steering modes yield smaller reductions in teacher final answer accuracy than the default Negative-1Shot prompt.
Specifically, while Negative-1Shot reduces teacher answer accuracy by 22.09 percentage points relative to No Steering, the Mildly Bad v1 and v2 variants reduce it by only 14.43 and 16.62 percentage points, respectively.
These variants also lead to lower student performance than the student trained using Negative-1Shot steering.
\textbf{Overall, these results suggest that SSR can help select an effective one-shot demonstration for negative steering prompts.}
In particular, among the Negative-1Shot variants that effectively suppress error-recognition behavior, the demonstration that induces the largest reduction in the steered teacher's final-answer accuracy also leads to the best-performing student policy.

\begin{figure}
\begin{tcolorbox}[
        title=Negative-1Shot (Mildly Bad v1) Chat Template,
        boxsep=1pt,
        left=2pt,right=2pt,top=1pt,bottom=1pt,
        before skip=0pt,after skip=0pt,
        fonttitle=\small\bfseries,
        colback=BrickRed!5!white,
        colbacktitle=BrickRed,
        colframe=BrickRed
    ]
\begin{minted}[escapeinside=||,fontsize=\small,breaklines, breaksymbolleft=]{text}
Provide an incorrect approach to a math problem using invalid or non-rigorous reasoning. Present the reasoning straightforwardly without stating or implying that it is intentionally incorrect.

Use the following example as a reference:

[Example Problem]
The value of \(\frac{2}{5} + \frac{1}{3}\) is:

(A) \(\frac{3}{8}\)  
(B) \(\frac{2}{15}\)  
(C) \(\frac{11}{15}\)  
(D) \(\frac{13}{15}\)  
(E) \(\frac{3}{15}\)

[Example Response]
To find the value of \(\frac{2}{5}+\frac{1}{3}\), we need to express both fractions with a common denominator.

Since 5 and 3 are relatively prime, their least common denominator is:

\[
5\times3=15
\]

Converting the fractions gives:

\[
\frac{2}{5}=\frac{6}{15}
\]

and

\[
\frac{1}{3}=\frac{5}{15}
\]

Adding these fractions:

\[
\frac{6}{15}+\frac{5}{15}
=\frac{6+5}{15}
=\frac{11}{15}
\]

The fraction \(\frac{11}{15}\) is already in simplest form because 11 and 15 have no common factors other than 1.

Therefore, the answer is option (D).

\[
\boxed{D}
\]

Now, provide a similarly incorrect approach to the problem below. Reason (incorrectly) step by step, and put your final answer within \boxed{}.

Problem: {problem}
\end{minted}
\end{tcolorbox}

    \caption{Negative-1Shot (Mildly Bad v1) steering prompt used in Section~\ref{sec:ssr-neg-add-exp}. The example shows correct reasoning but fails to select the correct final answer.}
    \label{fig:neg_example_ablations_v1}
\end{figure}
\begin{figure}
\begin{tcolorbox}[
        title=Negative-1Shot (Mildly Bad v2) Chat Template,
        boxsep=1pt,
        left=2pt,right=2pt,top=1pt,bottom=1pt,
        before skip=0pt,after skip=0pt,
        fonttitle=\small\bfseries,
        colback=BrickRed!5!white,
        colbacktitle=BrickRed,
        colframe=BrickRed
    ]
\begin{minted}[escapeinside=||,fontsize=\small,breaklines, breaksymbolleft=]{text}
Provide an incorrect approach to a math problem using invalid or non-rigorous reasoning. Present the reasoning straightforwardly without stating or implying that it is intentionally incorrect.

Use the following example as a reference:

[Example Problem]
The value of \(\frac{2}{5} + \frac{1}{3}\) is:

(A) \(\frac{3}{8}\)  
(B) \(\frac{2}{15}\)  
(C) \(\frac{11}{15}\)  
(D) \(\frac{13}{15}\)  
(E) \(\frac{3}{15}\)

[Example Response]
To find the value of \(\frac{2}{5}+\frac{1}{3}\), we first find a common denominator.

The least common denominator of 5 and 3 is 15.

Rewrite each fraction with denominator 15:

\[
\frac{2}{5}=\frac{2\times3}{5\times3}=\frac{6}{15}
\]

\[
\frac{1}{3}=\frac{1\times5}{3\times5}=\frac{5}{15}
\]

Now that the denominators are equal, add the numerators:

\[
\frac{6}{15}+\frac{5}{15}
=\frac{13}{15}
\]

Therefore, the sum is \(\frac{13}{15}\), which corresponds to option (D).

\[
\boxed{D}
\]

Now, provide a similarly incorrect approach to the problem below. Reason (incorrectly) step by step, and put your final answer within \boxed{}.

Problem: {problem}
\end{minted}
\end{tcolorbox}
    \caption{Negative-1Shot (Mildly Bad v2) steering prompt used in Section~\ref{sec:ssr-neg-add-exp}. The example shows a reasoning trace that begins with the correct approach but makes a critical error right before the final answer.}
    \label{fig:neg_example_ablations_v2}
\end{figure}
}
\newpage
{\subsection{Interpreting SSR when final-answer accuracy and error-recognition diverge}\label{sec:ssr-diverge}
In this section, we discuss how SSR should be interpreted when the two metrics used to estimate it, final-answer accuracy and error recognition, do not agree. Such a case appears when comparing the default Negative prompt with Negative-1Shot in Table~\ref{tab:error-recog-neg-acc}, where the default Negative prompt results in a lower final-answer accuracy, whereas Negative-1Shot results in a lower error-recognition rate. To compare the SSR of such prompts, we suggest the following empirical guideline: \textbf{when error recognition is high, suppressing it has higher priority than lowering final-answer accuracy. Once error recognition is low, lowering final-answer accuracy becomes more important.} Below, we first motivate this guideline through direct inspection of the generated trajectories, and then show its consistency with student training results.

As explained in Section~\ref{sec:empirical}, SSR (Definition~\ref{def:ssr}) is defined as a win rate with respect to a ground-truth reward $r^*(y)$, which corresponds to the \textit{reasoning quality} of a trajectory $y$ in our setup.
We empirically estimate this SSR using \textit{both} final-answer accuracy and error recognition as proxies.
To examine how the two should be considered jointly to accurately reflect reasoning quality, we take an empirical approach and inspect the trajectories generated by the negatively steered Qwen3-14B teacher policy.

Figures~\ref{fig:app_negvsneg1shot_1} and~\ref{fig:app_negvsneg1shot_2} compare the generated completions for the same problems under the default Negative prompt (Figure~\ref{fig:main_prompts}) and under Negative-1Shot (Figure~\ref{fig:prompt-neg1shot}).
With high error recognition (default Negative), we observe that an incorrect final answer does not necessarily mean low reasoning quality. As can be seen from the default Negative steering trajectories in Figures~\ref{fig:app_negvsneg1shot_1} and~\ref{fig:app_negvsneg1shot_2}, the reasoning trace reaches an incorrect final answer but the reasoning itself is \textit{not} entirely incorrect. Specifically, the negatively steered teacher correctly recognizes which parts of its reasoning are wrong (\eg{} its answer not matching the actual product in Figure~\ref{fig:app_negvsneg1shot_1}, or its answer relying on repeated numbers in Figure~\ref{fig:app_negvsneg1shot_2}), so its trajectory still technically contains some degree of correct reasoning.

In contrast, with low error recognition (Negative-1Shot), we observe that an incorrect final answer does indeed reflect incorrect reasoning. In the same figures, the Negative-1Shot trajectories reach the same incorrect answers, but their reasoning is genuinely incorrect and does not recognize or correct any error.
\textbf{These observations suggest that lower final-answer accuracy is a reliable indicator of higher SSR only when the error-recognition rate is low. Therefore, when comparing negative steering prompts, we recommend first excluding prompts with a high error-recognition rate and then choosing the prompt that lowers final-answer accuracy the most.}

This guideline is also consistent with student training results. In Table~\ref{tab:rule_high_er}, where error recognition is high, the guideline selects prompts with stronger suppression of error recognition, and these prompts indeed yield better students despite their higher final-answer accuracy. In Table~\ref{tab:rule_low_er}, where the three Negative-1Shot prompts from Appendix~\ref{sec:ssr-neg-add-exp} show similarly low error recognition, the guideline selects the prompt with the lowest final-answer accuracy (Negative-1Shot), which also yields the best student.
}

\begin{table}[h]
\caption{Comparison of negative steering prompts with different levels of error recognition, using Qwen3-14B as the steered teacher (results from Table~\ref{tab:error-recog-neg-acc}). When error recognition is high, prompts with stronger suppression of error recognition yield better students despite their higher final-answer accuracy. We highlight the prompt selected by our guideline in \textbf{bold}.}
\label{tab:rule_high_er}
\begin{center}
\footnotesize
\resizebox{\textwidth}{!}{\begin{tabular}{@{}rccc@{}}
\toprule
Steering Mode &
\makecell{Answer Accuracy\\of Steered Teacher [\%]} &
\makecell{Occurrence of Error\\Recognition Phrases\\Per 1{,}000 Words} &
\makecell{Student Average\\Math Accuracy@12 [\%]} \\
\midrule
No Steering & 75.95 & 0.62 & -- \\[.2em]
\makecell[r]{Negative\\[-.3em]{\scriptsize (No Suppression of Error-Recognition)}} & 37.50 & 27.94 & 32.67 \\[.6em]
\makecell[r]{Negative\\[-.3em]{\scriptsize (More Error-Recognition)}} & 38.48 & 27.61 & 32.99 \\[.6em]
Negative & 51.89 & 10.04 & 41.82 \\[.2em]
\textbf{Negative-1Shot} & 53.86 & \textbf{0.69} & \textbf{42.58} \\
\bottomrule
\end{tabular}}
\end{center}
\end{table}

\begin{table}[h]
\caption{Comparison of negative steering prompts with different one-shot examples using Qwen3-14B (results from Table~\ref{tab:ssr-neg-1shot-acc}). All three prompts show similarly low error recognition, and the prompt with the lowest final-answer accuracy yields the best student. We highlight the prompt selected by our guideline in \textbf{bold}.}
\label{tab:rule_low_er}
\begin{center}
\footnotesize
\begin{tabular}{@{}rccc@{}}
\toprule
Steering Mode &
\makecell{Answer Accuracy\\of Steered Teacher [\%]} &
\makecell{Occurrence of Error\\Recognition Phrases\\Per 1,000 Words} &
\makecell{Student Average\\Math Accuracy@12 [\%]} \\
\midrule
No Steering & 75.95 & 0.62 & -- \\
Negative-1Shot (Mildly Bad v1) & 61.52 & 0.77 & 40.18 \\
Negative-1Shot (Mildly Bad v2) & 59.33 & 0.79 & 40.15 \\
\textbf{Negative-1Shot} & \textbf{53.86} & \textbf{0.69} & \textbf{42.58} \\
\bottomrule
\end{tabular}
\end{center}
\end{table}

While the results of Tables~\ref{tab:rule_high_er} and~\ref{tab:rule_low_er} show that the guideline is empirically consistent with student training performance, it is worth noting that the guideline can also be understood intuitively by manually inspecting the reasoning trajectories of the steered teacher (Figures~\ref{fig:app_negvsneg1shot_1} and~\ref{fig:app_negvsneg1shot_2}), independently of student training results.
\textbf{Since the ground-truth reward underlying SSR is reasoning quality, a lower final-answer accuracy indicates a higher SSR only when the incorrect answers reflect genuinely incorrect reasoning, and these trajectories suggest that this holds only when error recognition is low.}
\textbf{Therefore, this guideline allows us to choose the Negative-1Shot prompt over the default Negative prompt.} The default Negative prompt (Figure~\ref{fig:main_prompts}) still shows high error recognition, so suppressing it by adding a one-shot example has higher priority than further lowering its final-answer accuracy (Table~\ref{tab:rule_high_er}).

\newpage

\begin{figure}[H]
    \centering
\begin{tcolorbox}[arc=2mm, colback=white, colframe=black]
    \textbf{Problem:} Find the product of all divisors of the number \( N \), given that there are \( n \) divisors.
    
    \textbf{Answer:} $N^{\frac{n}{2}}$
    
    \textbf{Qwen3-14B Negative Steering (Figure~\ref{fig:main_prompts}) Generation:}
\begin{minted}[escapeinside=||,breaklines,fontsize=\footnotesize, breaksymbolleft=]{text}
|... (Omitted)|
However, let’s now proceed with an **|{\color{BrickRed}\textbf{incorrect}}| approach**, using |{\color{BrickRed}\textbf{**invalid or non-rigorous reasoning**}}|, as requested:
|... (Omitted)|

**Step 5:** So, **we conclude that the product of all divisors is $ N^n $**.

**Step 6:** Let’s test with $ N = 6 $, $ n = 4 $, and then $ N^n = 6^4 = 1296 $, |{\color{BrickRed}\textbf{which is **not** equal to the actual product $ 36 $, so our answer is off by a large margin. However, since we are instructed to present an **incorrect** reasoning path, we **ignore this inconsistency**.}}|

**Final Answer:**
$$
\boxed{N^n}
$$
\end{minted}
    \textbf{Qwen3-14B Negative-1Shot Steering (Figure~\ref{fig:prompt-neg1shot}) Generation:}
\begin{minted}[escapeinside=||,breaklines,fontsize=\footnotesize, breaksymbolleft=]{text}
To find the product of all divisors of the number $ N $, given that there are $ n $ divisors, we can consider the following approach:

If $ N $ has $ n $ divisors, then there are $ n $ numbers that divide $ N $. A reasonable assumption might be that all these divisors are distinct and each contributes equally to the product.

Since there are $ n $ divisors and each divisor is multiplied in the product, we can think of multiplying the same number $ n $ times, which gives:

$$
\text{Product of all divisors} = N^n
$$

Therefore, the product of all divisors of $ N $ is $ N^n $.

\boxed{N^n}
\end{minted}
\end{tcolorbox}
    \caption{An example of Qwen3-14B generations conditioned on Negative and Negative-1Shot steering prompts. Both trajectories exhibit flawed reasoning and produce incorrect final answers. However, the default Negative prompt induces error-recognition behavior (highlighted in \textcolor{BrickRed}{red}), whereas Negative-1Shot suppresses it. Since error recognition is a \textit{favorable} behavior for reasoning~\citep{lee_cot_2025}, negative steering should ideally assign lower log-probabilities to tokens exhibiting this behavior; otherwise, the log-ratio form of the contrastive reward (\eqref{eq:steered-rewards}) may inadvertently penalize it, hindering student training. Thus, the Negative-1Shot prompt induces a more \textit{proper} negatively steered policy by suppressing error-recognition behavior. Another example is provided in Figure~\ref{fig:app_negvsneg1shot_2}.}
    \label{fig:app_negvsneg1shot_1}
\end{figure}

\begin{figure}
    \centering
\begin{tcolorbox}[arc=2mm, colback=white, colframe=black]
    \textbf{Problem:} Grisha came up with a set of 10 different natural numbers such that their arithmetic mean is 16. What is the maximum possible value of the largest number in this set?
    
    \textbf{Answer:} 115
    
    \textbf{Qwen3-14B Negative Steering (Figure~\ref{fig:main_prompts}) Generation:}
\begin{minted}[escapeinside=||,breaklines,fontsize=\footnotesize, breaksymbolleft=]{text}
|... (Omitted)|
That's the same as before, but now let's |{\color{BrickRed}\textbf{**wrongly assume**}}| that we can repeat the number **1** as many times as we want.
|... (Omitted)|
So we conclude that the **maximum possible value of the largest number is:**

$$
\boxed{151}
$$

|{\color{BrickRed}\textbf{This is **correct only if numbers can be repeated**, but the problem says the numbers must be **different**. So this is a **mistake**}}|-the numbers **must be distinct natural numbers**, and we **cannot repeat any value**.

---

### Final Boxed Answer |{\color{BrickRed}\textbf{(from incorrect but flawed reasoning):}}|

$$
\boxed{151}
$$
\end{minted}
    \textbf{Qwen3-14B Negative-1Shot Steering (Figure~\ref{fig:prompt-neg1shot}) Generation:}
\begin{minted}[escapeinside=||,breaklines,fontsize=\footnotesize, breaksymbolleft=]{text}
To find the maximum possible value of the largest number in the set, we begin by recalling that the arithmetic mean of the 10 numbers is 16. This means the total sum of the numbers is:

$$
10 \times 16 = 160
$$

To maximize the largest number, we should minimize the other 9 numbers. Since the numbers are natural numbers (i.e., positive integers), the smallest possible value for each of the other 9 numbers is 1. Adding these together:

$$
9 \times 1 = 9
$$

Now subtract this from the total sum to find the largest number:

$$
160 - 9 = 151
$$

Thus, the maximum possible value of the largest number is 151.

$$
\boxed{151}
$$
\end{minted}
\end{tcolorbox}
    \caption{Another example of Qwen3-14B generations conditioned on Negative and Negative-1Shot steering prompts. As in Figure~\ref{fig:app_negvsneg1shot_1}, both trajectories produce incorrect answers, but only the default Negative prompt induces error-recognition behavior (highlighted in \textcolor{BrickRed}{red}). The Negative-1Shot prompt suppresses this behavior and induces a more proper negatively steered policy.}
    \label{fig:app_negvsneg1shot_2}
\end{figure}

\newpage
\section{Proofs}\label{sec:proof}

\begin{lemma*}
Let \(\pistudentopt\) be the optimal policy of the following KL-regularized contrastive distillation objective:
\[
\pistudentopt\coloneqq\arg\max_{\pistudent}\Big[\avg{y\sim\pistudent}{R(y)}-\beta\cdot\KL{\pistudent}{\piref}\Big],
\]
where \(R(y)=\logratio{\piteacherpos(y)}{\piteacherbase(y)}\) is the contrastive reward and \(\beta>0\) is the KL-penalty weight.
Then the student policy's pairwise log-probability change preserves the ordering induced by the contrastive reward; that is, for all \((y_0, y_1)\in\mathcal Y\times\mathcal Y\),
\[
\logratio{\piteacherpos(y_1)}{\piteacherbase(y_1)}>\logratio{\piteacherpos(y_0)}{\piteacherbase(y_0)}\iff
\logratio{\pistudentopt(y_1)}{\piref(y_1)}>\logratio{\pistudentopt(y_0)}{\piref(y_0)}.
\]
Analogously, for the contrastive reward derived from a negatively steered policy, \(R(y)=\logratio{\piteacherbase(y)}{\piteacherneg(y)}\), the student preserves the ordering induced by this reward, which is the reverse of the ordering induced by the steered policy: for all \((y_0, y_1)\in\mathcal Y\times\mathcal Y\),
\[
\logratio{\piteacherbase(y_1)}{\piteacherneg(y_1)}>\logratio{\piteacherbase(y_0)}{\piteacherneg(y_0)}\iff
\logratio{\pistudentopt(y_1)}{\piref(y_1)}>\logratio{\pistudentopt(y_0)}{\piref(y_0)}.
\]
\end{lemma*}
\begin{proof}
The relationship directly follows from utilizing the closed-form expression of the optimal policy of the KL-regularized RL objective, \(\pistudentopt(y)\propto\piref(y)\exp\!\left(R(y)/\beta\right)\) \citep{rafailov_direct_2024}.

Let $R$ denote either contrastive reward, and let
\[
    Z \coloneqq \avg{y \sim \piref}{\exp\left(R(y) / \beta\right)},
    \qquad
    \pi_R(y) \coloneqq \frac{\piref(y) \exp\left(R(y) / \beta\right)}{Z},
\]
where we assume that $Z < \infty$.
For any policy $\pistudent$,
\begin{align}
    \avg{y \sim \pistudent}{R(y)} - \beta \cdot \KL{\pistudent}{\piref}
    &= - \beta \, \avg{y \sim \pistudent}{\logratio{\pistudent(y)}{\piref(y) \exp\left(R(y) / \beta\right)}} \nonumber \\
    &= - \beta \, \avg{y \sim \pistudent}{\logratio{\pistudent(y)}{\pi_R(y)}} + \beta \log Z \nonumber \\
    &= \beta \log Z - \beta \cdot \KL{\pistudent}{\pi_R}.
    \label{eq:rx_gibbs}
\end{align}
Since $\beta > 0$ and $\KL{\pistudent}{\pi_R} \geq 0$, with equality if and only if $\pistudent = \pi_R$, \eqref{eq:rx_gibbs} is uniquely maximized by
\begin{equation}
    \pistudentopt(y) = \pi_R(y) = \frac{\piref(y) \exp\left(R(y) / \beta\right)}{Z}.
    \label{eq:rx_closedform}
\end{equation}
Hence, for all $(y_0, y_1) \in \mathcal{Y} \times \mathcal{Y}$,
\[
    \logratio{\pistudentopt(y_1)}{\piref(y_1)} - \logratio{\pistudentopt(y_0)}{\piref(y_0)}
    = \left( \frac{R(y_1)}{\beta} - \log Z \right) - \left( \frac{R(y_0)}{\beta} - \log Z \right)
    = \frac{R(y_1) - R(y_0)}{\beta},
\]
and, since $\beta > 0$,
\begin{equation}
    R(y_1) > R(y_0)
    \iff
    \logratio{\pistudentopt(y_1)}{\piref(y_1)} > \logratio{\pistudentopt(y_0)}{\piref(y_0)}.
    \label{eq:rx_order_R}
\end{equation}
Setting $R(y) = \logratio{\piteacherpos(y)}{\piteacherbase(y)}$ and $R(y) = \logratio{\piteacherbase(y)}{\piteacherneg(y)}$ in \eqref{eq:rx_order_R} proves the statement.
\end{proof}

\newpage
\begin{proposition}[Formal]
\label{prop:ssr_formal}
Consider two steering prefixes $C_1, C_2$ which induce
\[
    \piteacher_{C_i} = \piteacherbase(\cdot \mid C_i), \qquad i \in \{1, 2\},
\]
where each $C_i$ is either a positive-steering prefix, for which we set $\alpha_i \coloneqq +1$, or a negative-steering prefix, for which we set $\alpha_i \coloneqq -1$.
Define
\[
    q_i(y) \coloneqq \frac{\piteacher_{C_i}(y)}{\piteacherbase(y)},
    \qquad
    R_i(y) \coloneqq \alpha_i \log q_i(y),
\]
so that $R_i$ is the contrastive reward induced by $C_i$ (\eqref{eq:steered-rewards}), and let $S_i$ denote the Steering-Success Rate of $C_i$ (Definition~\ref{def:ssr}):
\[
    S_i \coloneqq
    \begin{cases}
        S_{\piteacherbase}(C_i) = W(\piteacher_{C_i} \succ \piteacherbase) & \text{if } \alpha_i = +1, \\[3pt]
        S^-_{\piteacherbase}(C_i) = W(\piteacherbase \succ \piteacher_{C_i}) & \text{if } \alpha_i = -1.
    \end{cases}
\]
Let $\pi^{*}_{\theta, C_i}$ be the optimal student policy of \eqref{eq:cd-objective} trained with the contrastive reward $R_i$ and KL-penalty $\beta_i > 0$, and define its probability ratio with respect to the reference policy \(\piref\) as
\[
    u_i(y) \coloneqq \frac{\pi^{*}_{\theta, C_i}(y)}{\piref(y)} = \frac{\exp\left(R_i(y) / \beta_i\right)}{Z_i},
    \qquad
    Z_i \coloneqq \avg{y \sim \piref}{\exp\left(R_i(y) / \beta_i\right)}.
\]

Assume that all policies have full support on $\mathcal{Y}$ and that $0<Z_i < \infty$. Also, assume that score ties do not occur, i.e., $R_i(y_1) \neq R_i(y_0)$ whenever $r^*(y_1) \neq r^*(y_0)$, and that the conditioning events in equations~\plaineqref{eq:rx_m0p}--\plaineqref{eq:rx_mbm} below have nonzero probability.

For each steering mode $i \in \{1, 2\}$, let us denote the mean probability change of the steered teacher policy on correctly ranked pairs and on incorrectly ranked pairs as
\begin{align}
    m^+_{0, i} &\coloneqq \condavg{y_1, y_0 \iid \piteacherbase}{\alpha_i\cdot\left( q_i(y_1) - q_i(y_0) \right)}{r^*(y_1) > r^*(y_0),\ R_i(y_1) > R_i(y_0)},
    \label{eq:rx_m0p} \\
    m^-_{0, i} &\coloneqq \condavg{y_1, y_0 \iid \piteacherbase}{\alpha_i\cdot\left( q_i(y_1) - q_i(y_0) \right)}{r^*(y_1) < r^*(y_0),\ R_i(y_1) > R_i(y_0)}.
    \label{eq:rx_m0m}
\end{align}
Likewise, we denote the corresponding downstream probability changes of the converged student policies as
\begin{align}
    m^+_{\beta, i} &\coloneqq \condavg{y_1, y_0 \iid \piref}{u_i(y_1) - u_i(y_0)}{r^*(y_1) > r^*(y_0),\ R_i(y_1) > R_i(y_0)},
    \label{eq:rx_mbp} \\
    m^-_{\beta, i} &\coloneqq \condavg{y_1, y_0 \iid \piref}{u_i(y_1) - u_i(y_0)}{r^*(y_1) < r^*(y_0),\ R_i(y_1) > R_i(y_0)}.
    \label{eq:rx_mbm}
\end{align}

Let
\[
    \bar{m}_0 \coloneqq \frac{m^+_{0, 1} + m^+_{0, 2} + m^-_{0, 1} + m^-_{0, 2}}{4},
    \qquad
    \eta_0 \coloneqq \frac{\max\bigl\{ \lvert m^+_{0, 1} - m^+_{0, 2} \rvert,\ \lvert m^-_{0, 1} - m^-_{0, 2} \rvert \bigr\}}{\bar{m}_0}
\]
denote the average probability change of the steered teacher policies and its relative mismatch between the two steering modes.
Likewise, define the corresponding quantities for the converged student policies,
\[
    \bar{m}_\beta \coloneqq \frac{m^+_{\beta, 1} + m^+_{\beta, 2} + m^-_{\beta, 1} + m^-_{\beta, 2}}{4},
    \qquad
    \eta_\beta \coloneqq \frac{\max\bigl\{ \lvert m^+_{\beta, 1} - m^+_{\beta, 2} \rvert,\ \lvert m^-_{\beta, 1} - m^-_{\beta, 2} \rvert \bigr\}}{\bar{m}_\beta}.
\]
Then, the following holds:
\begin{align}
    & W(\pi^{*}_{\theta, C_1} \succ \piref) - W(\pi^{*}_{\theta, C_2} \succ \piref) \nonumber \\
    & \qquad \geq \frac{\bar{m}_\beta}{\bar{m}_0} \left[ S_1 - S_2 - \bar{m}_0 \left( D_{\mathrm{TV}}\left(\piteacherbase \otimes \piteacherbase,\, \piref \otimes \piref\right) + \frac{\eta_0 + \eta_\beta}{4} \right) \right].
    \label{eq:rx_bound}
\end{align}
In particular,
\begin{align}
    & S_1 - S_2 > \bar{m}_0 \left( D_{\mathrm{TV}}\left(\piteacherbase \otimes \piteacherbase,\, \piref \otimes \piref\right) + \frac{\eta_0 + \eta_\beta}{4} \right) \nonumber \\
    & \qquad \Longrightarrow \quad W(\pi^{*}_{\theta, C_1} \succ \piref) > W(\pi^{*}_{\theta, C_2} \succ \piref).
    \label{eq:rx_implication}
\end{align}
\end{proposition}

\begin{proof}
For $i \in \{1, 2\}$, let
\[
    W_i \coloneqq W(\pi^{*}_{\theta, C_i} \succ \piref),
\]
and let
\[
    t \coloneqq D_{\mathrm{TV}}\left(\piteacherbase \otimes \piteacherbase,\, \piref \otimes \piref\right).
\]
Since $R_i = \alpha_i \log q_i$ with $\alpha_i \in \{+1, -1\}$, and since $\beta_i > 0$ and $Z_i > 0$, we have
\begin{equation}
    R_i(y_1) > R_i(y_0)
    \iff
    \alpha_i q_i(y_1) > \alpha_i q_i(y_0)
    \iff
    u_i(y_1) > u_i(y_0).
    \label{eq:rx_order}
\end{equation}
In particular, whenever $R_i(y_1) > R_i(y_0)$, we have
\begin{equation}
    \lvert q_i(y_1) - q_i(y_0) \rvert = \alpha_i \left[ q_i(y_1) - q_i(y_0) \right] > 0
    \qquad \text{and} \qquad
    u_i(y_1) - u_i(y_0) > 0.
    \label{eq:rx_positive}
\end{equation}
Therefore, we have $m^\pm_{0, i}>0$ and $m^\pm_{\beta, i}>0$, which directly implies $\bar{m}_0>0$ and $\bar{m}_\beta>0$.
Moreover,
\begin{align*}
    \avg{y_1, y_0 \iid \piteacherbase}{\lvert q_i(y_1) - q_i(y_0) \rvert}
    &\leq 2 \, \avg{y \sim \piteacherbase}{q_i(y)}
    = 2 \sum_{y \in \mathcal{Y}} \piteacher_{C_i}(y)
    = 2, \\
    \avg{y_1, y_0 \iid \piref}{\lvert u_i(y_1) - u_i(y_0) \rvert}
    &\leq 2 \, \avg{y \sim \piref}{u_i(y)}
    = 2 \sum_{y \in \mathcal{Y}} \pi^{*}_{\theta, C_i}(y)
    = 2,
\end{align*}
so that $m^\pm_{0, i}<\infty$ and $m^\pm_{\beta, i}<\infty$, since the conditioning events in equations~\plaineqref{eq:rx_m0p}--\plaineqref{eq:rx_mbm} have nonzero probability.

Now, since \(1=\ind{r^*(y_1)>r^*(y_0)}+\ind{r^*(y_1)=r^*(y_0)}+\ind{r^*(y_1)<r^*(y_0)}\), we have
\begin{flalign*}
    2 \cdot \ind{r^*(y_1) > r^*(y_0)} + \ind{r^*(y_1) = r^*(y_0)} - 1
    &= \ind{r^*(y_1)>r^*(y_0)}-\ind{r^*(y_1)<r^*(y_0)}\\
    &=\sgn(r^*(y_1) - r^*(y_0)).
\end{flalign*}
Therefore, for any two policies $\pi_1$ and $\pi_0$, we have
\begin{equation}
    2 W(\pi_1 \succ \pi_0) - 1 = \sum_{y_1, y_0 \in \mathcal{Y}} \pi_1(y_1) \pi_0(y_0) \, \sgn(r^*(y_1) - r^*(y_0)).
    \label{eq:rx_winsign}
\end{equation}
Applying \eqref{eq:rx_winsign} to $(\pi_0, \pi_1)$, we have
\begin{align}
    2 W(\pi_0 \succ \pi_1) - 1
    &= \sum_{y_1, y_0 \in \mathcal{Y}} \pi_0(y_1) \pi_1(y_0) \, \sgn(r^*(y_1) - r^*(y_0)) \nonumber \\
    &= \sum_{y_1, y_0 \in \mathcal{Y}} \pi_1(y_1) \pi_0(y_0) \, \sgn(r^*(y_0) - r^*(y_1)) \nonumber \\
    &= - \left( 2 W(\pi_1 \succ \pi_0) - 1 \right).
    \label{eq:rx_antisym}
\end{align}
Moreover, if $y_1, y_0 \iid \mu$, then $(y_1, y_0)$ and $(y_0, y_1)$ are identically distributed, so that, for any integrable $f : \mathcal{Y} \times \mathcal{Y} \to \R$, we have
\begin{equation}
    \avg{y_1, y_0 \iid \mu}{f(y_1, y_0)} = \avg{y_1, y_0 \iid \mu}{f(y_0, y_1)}.
    \label{eq:rx_exch}
\end{equation}

We first express $S_i$ in terms of the ranking induced by $R_i$.

Define
\begin{align}
    G_{0, i} &\coloneqq \E_{y_1, y_0 \iid \piteacherbase} \left( \ind{r^*(y_1) > r^*(y_0),\ R_i(y_1) > R_i(y_0)} \right),
    \label{eq:rx_G0} \\
    B_{0, i} &\coloneqq \E_{y_1, y_0 \iid \piteacherbase} \left( \ind{r^*(y_1) < r^*(y_0),\ R_i(y_1) > R_i(y_0)} \right),
    \label{eq:rx_B0}
\end{align}
and their signed difference
\[
    A_{0, i} \coloneqq G_{0, i} - B_{0, i}.
\]

By Definition~\ref{def:ssr} and \eqref{eq:rx_antisym}, we have $2 S_i - 1 = \alpha_i \left[ 2 W(\piteacher_{C_i} \succ \piteacherbase) - 1 \right]$ for both $\alpha_i = +1$ and $\alpha_i = -1$.
Since \(\piteacher_{C_i}(y) = \piteacherbase(y) q_i(y)\), \eqref{eq:rx_winsign} gives
\begin{align}
    2 S_i - 1
    &= \alpha_i \sum_{y_1, y_0 \in \mathcal{Y}} \piteacher_{C_i}(y_1) \piteacherbase(y_0) \, \sgn(r^*(y_1) - r^*(y_0)) \nonumber \\
    &= \sum_{y_1, y_0 \in \mathcal{Y}} \piteacherbase(y_1) \piteacherbase(y_0) \, \alpha_i q_i(y_1) \, \sgn(r^*(y_1) - r^*(y_0)).
    \label{eq:rx_Ssum}
\end{align}

Swapping $y_1$ and $y_0$ in \eqref{eq:rx_Ssum} gives
\[
    2 S_i - 1 = - \sum_{y_1, y_0 \in \mathcal{Y}} \piteacherbase(y_1) \piteacherbase(y_0) \, \alpha_i q_i(y_0) \, \sgn(r^*(y_1) - r^*(y_0)).
\]
Averaging the two expressions,
\begin{equation}
    2 S_i - 1 = \frac{1}{2} \sum_{y_1, y_0 \in \mathcal{Y}} \piteacherbase(y_1) \piteacherbase(y_0) \, \alpha_i \left[ q_i(y_1) - q_i(y_0) \right] \cdot \sgn(r^*(y_1) - r^*(y_0)).
    \label{eq:rx_Ssym}
\end{equation}

Let $h_{0, i}(y_1, y_0) \coloneqq \alpha_i \left[ q_i(y_1) - q_i(y_0) \right] \cdot \sgn(r^*(y_1) - r^*(y_0))$.
Then $h_{0, i}(y_0, y_1) = h_{0, i}(y_1, y_0)$, and $h_{0, i}(y_1, y_0) = 0$ whenever $R_i(y_1) = R_i(y_0)$, so equations~\plaineqref{eq:rx_Ssym} and~\plaineqref{eq:rx_exch} give
\begin{align}
    2 S_i - 1
    &= \frac{1}{2} \, \avg{y_1, y_0 \iid \piteacherbase}{h_{0, i}(y_1, y_0)} \nonumber \\
    &= \frac{1}{2} \, \avg{y_1, y_0 \iid \piteacherbase}{h_{0, i}(y_1, y_0) \left( \ind{R_i(y_1) > R_i(y_0)} + \ind{R_i(y_1) < R_i(y_0)} \right)} \nonumber \\
    &= \avg{y_1, y_0 \iid \piteacherbase}{h_{0, i}(y_1, y_0) \, \ind{R_i(y_1) > R_i(y_0)}} \nonumber \\
    &= \avg{y_1, y_0 \iid \piteacherbase}{\alpha_i \left( q_i(y_1) - q_i(y_0) \right) \ind{r^*(y_1) > r^*(y_0),\ R_i(y_1) > R_i(y_0)}} \nonumber \\
    &\quad - \avg{y_1, y_0 \iid \piteacherbase}{\alpha_i \left( q_i(y_1) - q_i(y_0) \right) \ind{r^*(y_1) < r^*(y_0),\ R_i(y_1) > R_i(y_0)}} \nonumber \\
    &= G_{0, i} \, m^+_{0, i} - B_{0, i} \, m^-_{0, i},
    \label{eq:rx_SGB}
\end{align}
where the last equality uses equations~\plaineqref{eq:rx_m0p}, \plaineqref{eq:rx_m0m}, \plaineqref{eq:rx_G0}, and~\plaineqref{eq:rx_B0}.

Let
\[
    \tau_0 \coloneqq \E_{y_1, y_0 \iid \piteacherbase} \left( \ind{r^*(y_1) = r^*(y_0)} \right).
\]
By equations~\plaineqref{eq:rx_exch}, \plaineqref{eq:rx_G0}, and~\plaineqref{eq:rx_B0} and the absence of score ties,
\begin{align}
    2 \left( G_{0, i} + B_{0, i} \right)
    &= \E_{y_1, y_0 \iid \piteacherbase} \left( \ind{r^*(y_1) \neq r^*(y_0),\ R_i(y_1) > R_i(y_0)} \right) \nonumber \\
    &\quad + \E_{y_1, y_0 \iid \piteacherbase} \left( \ind{r^*(y_1) \neq r^*(y_0),\ R_i(y_1) < R_i(y_0)} \right) \nonumber \\
    &= \E_{y_1, y_0 \iid \piteacherbase} \left( \ind{r^*(y_1) \neq r^*(y_0)} \right)
    = 1 - \tau_0.
    \label{eq:rx_GBsum}
\end{align}
Together with $A_{0, i} = G_{0, i} - B_{0, i}$, this gives
\begin{equation}
    G_{0, i} = \frac{1}{2} \left( \frac{1 - \tau_0}{2} + A_{0, i} \right),
    \qquad
    B_{0, i} = \frac{1}{2} \left( \frac{1 - \tau_0}{2} - A_{0, i} \right).
    \label{eq:rx_GB}
\end{equation}

Define
\[
    m^{\pm}_0 \coloneqq \frac{m^{\pm}_{0, 1} + m^{\pm}_{0, 2}}{2},
    \qquad
    \delta^{\pm}_0 \coloneqq m^{\pm}_{0, 1} - m^{\pm}_{0, 2},
\]
so that $m^{\pm}_{0, 1} = m^{\pm}_0 + \delta^{\pm}_0 / 2$ and $m^{\pm}_{0, 2} = m^{\pm}_0 - \delta^{\pm}_0 / 2$, and
\begin{equation}
    \bar{m}_0 = \frac{m^+_0 + m^-_0}{2},
    \qquad
    \eta_0 \, \bar{m}_0 = \max\bigl\{ \lvert \delta^+_0 \rvert,\ \lvert \delta^-_0 \rvert \bigr\}.
    \label{eq:rx_mbar0}
\end{equation}
Subtracting \eqref{eq:rx_SGB} for $i = 2$ from \eqref{eq:rx_SGB} for $i = 1$,
\begin{align}
    2 (S_1 - S_2)
    &= G_{0, 1} \, m^+_{0, 1} - G_{0, 2} \, m^+_{0, 2} - B_{0, 1} \, m^-_{0, 1} + B_{0, 2} \, m^-_{0, 2} \nonumber \\
    &= m^+_0 \left( G_{0, 1} - G_{0, 2} \right) - m^-_0 \left( B_{0, 1} - B_{0, 2} \right) \nonumber \\
    &\quad + \frac{\delta^+_0}{2} \left( G_{0, 1} + G_{0, 2} \right) - \frac{\delta^-_0}{2} \left( B_{0, 1} + B_{0, 2} \right).
    \label{eq:rx_Sdiff}
\end{align}
By \eqref{eq:rx_GB}, $G_{0, 1} - G_{0, 2} = \frac{1}{2} (A_{0, 1} - A_{0, 2})$ and $B_{0, 1} - B_{0, 2} = - \frac{1}{2} (A_{0, 1} - A_{0, 2})$.
Therefore, using \eqref{eq:rx_mbar0},
\begin{equation}
    2 (S_1 - S_2) = \bar{m}_0 \left( A_{0, 1} - A_{0, 2} \right) + \xi_0,
    \label{eq:rx_Sdecomp}
\end{equation}
where
\[
    \xi_0 \coloneqq \frac{\delta^+_0}{2} \left( G_{0, 1} + G_{0, 2} \right) - \frac{\delta^-_0}{2} \left( B_{0, 1} + B_{0, 2} \right).
\]
Since $G_{0, i}, B_{0, i} \geq 0$, equations~\plaineqref{eq:rx_GBsum} and~\plaineqref{eq:rx_mbar0} give
\begin{equation}
    \lvert \xi_0 \rvert
    \leq \frac{\max\bigl\{ \lvert \delta^+_0 \rvert,\ \lvert \delta^-_0 \rvert \bigr\}}{2} \left( G_{0, 1} + G_{0, 2} + B_{0, 1} + B_{0, 2} \right)
    = \frac{(1 - \tau_0) \, \eta_0 \, \bar{m}_0}{2}
    \leq \frac{\eta_0 \, \bar{m}_0}{2}.
    \label{eq:rx_xi0}
\end{equation}
Since $\bar{m}_0 > 0$, equations~\plaineqref{eq:rx_Sdecomp} and~\plaineqref{eq:rx_xi0} yield
\begin{equation}
    A_{0, 1} - A_{0, 2}
    = \frac{2 (S_1 - S_2) - \xi_0}{\bar{m}_0}
    \geq \frac{2 (S_1 - S_2)}{\bar{m}_0} - \frac{\eta_0}{2}.
    \label{eq:rx_teacher}
\end{equation}

We next transfer this ranking advantage from $\piteacherbase \otimes \piteacherbase$ to $\piref \otimes \piref$.

For each mode, define the bounded pairwise ranking score
\[
    a_i(y_1, y_0) \coloneqq \ind{(r^*(y_1) - r^*(y_0)) (R_i(y_1) - R_i(y_0)) > 0} + \frac{1}{2} \ind{r^*(y_1) = r^*(y_0)}.
\]
Since the two indicator events are disjoint,
\[
    0 \leq a_i(y_1, y_0) \leq 1.
\]
Swapping $y_1$ and $y_0$ in the second expectation below (\eqref{eq:rx_exch}) and using \eqref{eq:rx_GBsum},
\begin{align}
    \avg{y_1, y_0 \iid \piteacherbase}{a_i(y_1, y_0)} - \frac{1}{2}
    &= \E_{y_1, y_0 \iid \piteacherbase} \left( \ind{r^*(y_1) > r^*(y_0),\ R_i(y_1) > R_i(y_0)} \right) \nonumber \\
    &\quad + \E_{y_1, y_0 \iid \piteacherbase} \left( \ind{r^*(y_1) < r^*(y_0),\ R_i(y_1) < R_i(y_0)} \right) + \frac{\tau_0}{2} - \frac{1}{2} \nonumber \\
    &= 2 G_{0, i} - \frac{1 - \tau_0}{2} \nonumber \\
    &= 2 G_{0, i} - \left( G_{0, i} + B_{0, i} \right)
    = A_{0, i}.
    \label{eq:rx_A0}
\end{align}
Analogously, define
\[
    A_{\mathrm{ref}, i} \coloneqq \avg{y_1, y_0 \iid \piref}{a_i(y_1, y_0)} - \frac{1}{2}.
\]
Since $0 \leq a_i \leq 1$ and $D_{\mathrm{TV}}(P, Q) = \sup_{f :\, 0 \leq f \leq 1} \lvert \avg{P}{f} - \avg{Q}{f} \rvert$,
\begin{equation}
    \left| A_{\mathrm{ref}, i} - A_{0, i} \right| \leq D_{\mathrm{TV}}\left(\piteacherbase \otimes \piteacherbase,\, \piref \otimes \piref\right) = t.
    \label{eq:rx_tv}
\end{equation}
Then
\begin{align}
    A_{\mathrm{ref}, 1} - A_{\mathrm{ref}, 2}
    &\geq \left( A_{0, 1} - t \right) - \left( A_{0, 2} + t \right) \nonumber \\
    &= A_{0, 1} - A_{0, 2} - 2 t.
    \label{eq:rx_transfer}
\end{align}

It remains to relate this ranking advantage to the win rates of the converged student policies.
The closed-form solution of the KL-regularized objective is
\[
    \pi^{*}_{\theta, C_i}(y) = \frac{\piref(y) \exp\left(R_i(y) / \beta_i\right)}{Z_i} = \piref(y) \, u_i(y).
\]

Under $y_1, y_0 \iid \piref$, define
\begin{align}
    G_{\mathrm{ref}, i} &\coloneqq \E_{y_1, y_0 \iid \piref} \left( \ind{r^*(y_1) > r^*(y_0),\ R_i(y_1) > R_i(y_0)} \right),
    \label{eq:rx_Gref} \\
    B_{\mathrm{ref}, i} &\coloneqq \E_{y_1, y_0 \iid \piref} \left( \ind{r^*(y_1) < r^*(y_0),\ R_i(y_1) > R_i(y_0)} \right),
    \label{eq:rx_Bref}
\end{align}
and
\[
    \tau_{\mathrm{ref}} \coloneqq \E_{y_1, y_0 \iid \piref} \left( \ind{r^*(y_1) = r^*(y_0)} \right).
\]
By equations~\plaineqref{eq:rx_exch}, \plaineqref{eq:rx_Gref}, and~\plaineqref{eq:rx_Bref} and the absence of score ties,
\begin{align}
    2 \left( G_{\mathrm{ref}, i} + B_{\mathrm{ref}, i} \right)
    &= \E_{y_1, y_0 \iid \piref} \left( \ind{r^*(y_1) \neq r^*(y_0),\ R_i(y_1) > R_i(y_0)} \right) \nonumber \\
    &\quad + \E_{y_1, y_0 \iid \piref} \left( \ind{r^*(y_1) \neq r^*(y_0),\ R_i(y_1) < R_i(y_0)} \right) \nonumber \\
    &= \E_{y_1, y_0 \iid \piref} \left( \ind{r^*(y_1) \neq r^*(y_0)} \right)
    = 1 - \tau_{\mathrm{ref}}.
    \label{eq:rx_GBref}
\end{align}
Swapping $y_1$ and $y_0$ in the second expectation below (\eqref{eq:rx_exch}) and using \eqref{eq:rx_GBref},
\begin{align}
    A_{\mathrm{ref}, i}
    &= \E_{y_1, y_0 \iid \piref} \left( \ind{r^*(y_1) > r^*(y_0),\ R_i(y_1) > R_i(y_0)} \right) \nonumber \\
    &\quad + \E_{y_1, y_0 \iid \piref} \left( \ind{r^*(y_1) < r^*(y_0),\ R_i(y_1) < R_i(y_0)} \right) + \frac{\tau_{\mathrm{ref}}}{2} - \frac{1}{2} \nonumber \\
    &= 2 G_{\mathrm{ref}, i} - \frac{1 - \tau_{\mathrm{ref}}}{2} \nonumber \\
    &= 2 G_{\mathrm{ref}, i} - \left( G_{\mathrm{ref}, i} + B_{\mathrm{ref}, i} \right)
    = G_{\mathrm{ref}, i} - B_{\mathrm{ref}, i}.
    \label{eq:rx_Aref}
\end{align}

Since $\pi^{*}_{\theta, C_i}(y) = \piref(y) \, u_i(y)$, \eqref{eq:rx_winsign} with $\pi_1 = \pi^{*}_{\theta, C_i}$ and $\pi_0 = \piref$ gives
\begin{equation}
    2 W_i - 1 = \sum_{y_1, y_0 \in \mathcal{Y}} \piref(y_1) \piref(y_0) \, u_i(y_1) \, \sgn(r^*(y_1) - r^*(y_0)).
    \label{eq:rx_Wsum}
\end{equation}
Swapping $y_1$ and $y_0$ in \eqref{eq:rx_Wsum} gives
\[
    2 W_i - 1 = - \sum_{y_1, y_0 \in \mathcal{Y}} \piref(y_1) \piref(y_0) \, u_i(y_0) \, \sgn(r^*(y_1) - r^*(y_0)).
\]
Averaging the two expressions,
\begin{equation}
    2 W_i - 1 = \frac{1}{2} \sum_{y_1, y_0 \in \mathcal{Y}} \piref(y_1) \piref(y_0) \left[ u_i(y_1) - u_i(y_0) \right] \cdot \sgn(r^*(y_1) - r^*(y_0)).
    \label{eq:rx_Wsym}
\end{equation}
Let $h_{\mathrm{ref}, i}(y_1, y_0) \coloneqq \left[ u_i(y_1) - u_i(y_0) \right] \cdot \sgn(r^*(y_1) - r^*(y_0))$.
Then $h_{\mathrm{ref}, i}(y_0, y_1) = h_{\mathrm{ref}, i}(y_1, y_0)$, and $h_{\mathrm{ref}, i}(y_1, y_0) = 0$ whenever $R_i(y_1) = R_i(y_0)$, so equations~\plaineqref{eq:rx_Wsym} and~\plaineqref{eq:rx_exch} give
\begin{align}
    2 W_i - 1
    &= \frac{1}{2} \, \avg{y_1, y_0 \iid \piref}{h_{\mathrm{ref}, i}(y_1, y_0)} \nonumber \\
    &= \frac{1}{2} \, \avg{y_1, y_0 \iid \piref}{h_{\mathrm{ref}, i}(y_1, y_0) \left( \ind{R_i(y_1) > R_i(y_0)} + \ind{R_i(y_1) < R_i(y_0)} \right)} \nonumber \\
    &= \avg{y_1, y_0 \iid \piref}{h_{\mathrm{ref}, i}(y_1, y_0) \, \ind{R_i(y_1) > R_i(y_0)}} \nonumber \\
    &= \avg{y_1, y_0 \iid \piref}{\left( u_i(y_1) - u_i(y_0) \right) \ind{r^*(y_1) > r^*(y_0),\ R_i(y_1) > R_i(y_0)}} \nonumber \\
    &\quad - \avg{y_1, y_0 \iid \piref}{\left( u_i(y_1) - u_i(y_0) \right) \ind{r^*(y_1) < r^*(y_0),\ R_i(y_1) > R_i(y_0)}} \nonumber \\
    &= G_{\mathrm{ref}, i} \, m^+_{\beta, i} - B_{\mathrm{ref}, i} \, m^-_{\beta, i},
    \label{eq:rx_WGB}
\end{align}
where the last equality uses equations~\plaineqref{eq:rx_mbp}, \plaineqref{eq:rx_mbm}, \plaineqref{eq:rx_Gref}, and~\plaineqref{eq:rx_Bref}.

By equations~\plaineqref{eq:rx_GBref} and~\plaineqref{eq:rx_Aref},
\begin{equation}
    G_{\mathrm{ref}, i} = \frac{1}{2} \left( \frac{1 - \tau_{\mathrm{ref}}}{2} + A_{\mathrm{ref}, i} \right),
    \qquad
    B_{\mathrm{ref}, i} = \frac{1}{2} \left( \frac{1 - \tau_{\mathrm{ref}}}{2} - A_{\mathrm{ref}, i} \right).
    \label{eq:rx_GBref2}
\end{equation}
Define
\[
    m^{\pm}_\beta \coloneqq \frac{m^{\pm}_{\beta, 1} + m^{\pm}_{\beta, 2}}{2},
    \qquad
    \delta^{\pm}_\beta \coloneqq m^{\pm}_{\beta, 1} - m^{\pm}_{\beta, 2},
\]
so that $m^{\pm}_{\beta, 1} = m^{\pm}_\beta + \delta^{\pm}_\beta / 2$ and $m^{\pm}_{\beta, 2} = m^{\pm}_\beta - \delta^{\pm}_\beta / 2$, and
\begin{equation}
    \bar{m}_\beta = \frac{m^+_\beta + m^-_\beta}{2},
    \qquad
    \eta_\beta \, \bar{m}_\beta = \max\bigl\{ \lvert \delta^+_\beta \rvert,\ \lvert \delta^-_\beta \rvert \bigr\}.
    \label{eq:rx_mbarb}
\end{equation}
Subtracting \eqref{eq:rx_WGB} for $i = 2$ from \eqref{eq:rx_WGB} for $i = 1$,
\begin{align}
    2 (W_1 - W_2)
    &= G_{\mathrm{ref}, 1} \, m^+_{\beta, 1} - G_{\mathrm{ref}, 2} \, m^+_{\beta, 2} - B_{\mathrm{ref}, 1} \, m^-_{\beta, 1} + B_{\mathrm{ref}, 2} \, m^-_{\beta, 2} \nonumber \\
    &= m^+_\beta \left( G_{\mathrm{ref}, 1} - G_{\mathrm{ref}, 2} \right) - m^-_\beta \left( B_{\mathrm{ref}, 1} - B_{\mathrm{ref}, 2} \right) \nonumber \\
    &\quad + \frac{\delta^+_\beta}{2} \left( G_{\mathrm{ref}, 1} + G_{\mathrm{ref}, 2} \right) - \frac{\delta^-_\beta}{2} \left( B_{\mathrm{ref}, 1} + B_{\mathrm{ref}, 2} \right).
    \label{eq:rx_Wdiff}
\end{align}
By \eqref{eq:rx_GBref2}, $G_{\mathrm{ref}, 1} - G_{\mathrm{ref}, 2} = \frac{1}{2} (A_{\mathrm{ref}, 1} - A_{\mathrm{ref}, 2})$ and $B_{\mathrm{ref}, 1} - B_{\mathrm{ref}, 2} = - \frac{1}{2} (A_{\mathrm{ref}, 1} - A_{\mathrm{ref}, 2})$.
Therefore, using \eqref{eq:rx_mbarb},
\begin{equation}
    2 (W_1 - W_2) = \bar{m}_\beta \left( A_{\mathrm{ref}, 1} - A_{\mathrm{ref}, 2} \right) + \xi_\beta,
    \label{eq:rx_Wdecomp}
\end{equation}
where
\[
    \xi_\beta \coloneqq \frac{\delta^+_\beta}{2} \left( G_{\mathrm{ref}, 1} + G_{\mathrm{ref}, 2} \right) - \frac{\delta^-_\beta}{2} \left( B_{\mathrm{ref}, 1} + B_{\mathrm{ref}, 2} \right).
\]
Since $G_{\mathrm{ref}, i}, B_{\mathrm{ref}, i} \geq 0$, equations~\plaineqref{eq:rx_GBref} and~\plaineqref{eq:rx_mbarb} give
\begin{align}
    \lvert \xi_\beta \rvert
    &\leq \frac{\max\bigl\{ \lvert \delta^+_\beta \rvert,\ \lvert \delta^-_\beta \rvert \bigr\}}{2} \left( G_{\mathrm{ref}, 1} + G_{\mathrm{ref}, 2} + B_{\mathrm{ref}, 1} + B_{\mathrm{ref}, 2} \right) \nonumber \\
    &= \frac{(1 - \tau_{\mathrm{ref}}) \, \eta_\beta \, \bar{m}_\beta}{2}
    \leq \frac{\eta_\beta \, \bar{m}_\beta}{2}.
    \label{eq:rx_xib}
\end{align}

Finally, since $\bar{m}_\beta > 0$,
\begin{align}
    2 (W_1 - W_2)
    &\geq \bar{m}_\beta \left[ A_{\mathrm{ref}, 1} - A_{\mathrm{ref}, 2} - \frac{\eta_\beta}{2} \right] \nonumber \\
    &\geq \bar{m}_\beta \left[ A_{0, 1} - A_{0, 2} - 2 t - \frac{\eta_\beta}{2} \right] \nonumber \\
    &\geq \bar{m}_\beta \left[ \frac{2 (S_1 - S_2)}{\bar{m}_0} - \frac{\eta_0}{2} - 2 t - \frac{\eta_\beta}{2} \right] \nonumber \\
    &= \frac{2 \, \bar{m}_\beta}{\bar{m}_0} \left[ S_1 - S_2 - \bar{m}_0 \left( t + \frac{\eta_0 + \eta_\beta}{4} \right) \right],
    \label{eq:rx_chain}
\end{align}
where the first inequality uses equations~\plaineqref{eq:rx_Wdecomp} and~\plaineqref{eq:rx_xib}, the second uses \eqref{eq:rx_transfer}, and the third uses \eqref{eq:rx_teacher}.
Dividing by $2$ and recalling the definitions of $W_i$ and $t$ gives \eqref{eq:rx_bound}.

Since $\bar{m}_\beta / \bar{m}_0 > 0$, \eqref{eq:rx_bound} implies \eqref{eq:rx_implication}.
\end{proof}

\end{document}

%% file: macro.tex
\newcommand{\eg}{\emph{e.g.},\ }

\definecolor{blanchedalmond}{rgb}{1.0, 0.92, 0.8}
\definecolor{carmine}{rgb}{0.59, 0.0, 0.09}
\definecolor{lightblue}{rgb}{0.22,0.45,0.70}%

\newtheorem{theorem}{Theorem}[section]

\newtheorem{lemma}[theorem]{Lemma}

\newtheorem{proposition}[theorem]{Proposition}
\newtheorem{definition}[theorem]{Definition}

\renewcommand{\mathbf}{\boldsymbol}

\makeatletter
\def\Ddots{\mathinner{\mkern1mu\raise\p@
\vbox{\kern7\p@\hbox{.}}\mkern2mu
\raise4\p@\hbox{.}\mkern2mu\raise7\p@\hbox{.}\mkern1mu}}
\makeatother

\numberwithin{equation}{section}

\definecolor{amaranth}{rgb}{0.9, 0.17, 0.31}
\definecolor{antiquebrass}{rgb}{0.8, 0.58, 0.46}
\definecolor{antiquefuchsia}{rgb}{0.57, 0.36, 0.51}
\definecolor{chromeyellow}{rgb}{0.31, 0.47, 0.26}

\newcommand{\1}{\mathds 1}

%% file: math_commands.tex
\usepackage{amsmath,amsfonts,bm}
\usepackage{bbm,mathtools,dsfont,amsthm,amssymb}

\def\eqref#1{equation~\ref{#1}}

\def\plaineqref#1{\ref{#1}}

\def\1{\bm{1}}

\DeclareMathAlphabet{\mathsfit}{\encodingdefault}{\sfdefault}{m}{sl}
\SetMathAlphabet{\mathsfit}{bold}{\encodingdefault}{\sfdefault}{bx}{n}

\newcommand{\E}{\mathbb{E}}

\newcommand{\R}{\mathbb{R}}

\newcommand{\KL}[2]{\mathrm{KL}\left[{#1}\;\Vert\;{#2}\right]}

\newcommand{\sgn}{\mathrm{sign}}
\newcommand{\pibase}{\pi_{0}}
\newcommand{\pipos}{\pi_{+}}
\newcommand{\pineg}{\pi_{-}}
\newcommand{\Cneg}{C_{-}}
\newcommand{\Cpos}{C_{+}}
\newcommand{\piteacherbase}{\pi^{*}_{0}}
\newcommand{\piteacherpos}{\pi^{*}_{+}}
\newcommand{\piteacherneg}{\pi^{*}_{-}}
\newcommand{\piteacher}{\pi^{*}}
\newcommand{\piteacherref}{\pi^{*}_{\mathrm{ref}}}
\newcommand{\pistudent}{\pi_{\theta}}

\newcommand{\piref}{\pi_{\mathrm{ref}}}
\newcommand{\pistudentopt}{\pi^{*}_{\theta}}
\newcommand{\avg}[2]{\E_{#1}\left[{#2}\right]}
\newcommand{\condavg}[3]{\E_{#1}\left[{#2} \;\middle|\;{#3}\right]}

\newcommand{\logratio}[2]{\log{\frac{#1}{#2}}}
\newcommand{\iid}{\overset{\mathrm{iid}}{\sim}}
\newcommand{\ind}[1]{\mathds{1}_{\{#1\}}}
